%% file: arxiv.tex
\documentclass[11pt]{article}

\usepackage[preprint]{acl}

\usepackage{times}
\usepackage{latexsym}
\usepackage[T1]{fontenc}
\usepackage[utf8]{inputenc}
\usepackage{microtype}
\usepackage{inconsolata}
\usepackage{graphicx}

\usepackage{amsmath,amssymb}
\usepackage{booktabs}
\usepackage{multirow}
\usepackage{xcolor}
\usepackage{colortbl}
\definecolor{DegOrange}{RGB}{226,140,80}   
\definecolor{ImpGreen}{RGB}{95,160,210}    
\newcommand{\dlt}[1]{\textsubscript{\,\color{black!55}#1}}  
\usepackage{enumitem}
\usepackage{algorithm}
\usepackage{placeins}
\usepackage[noend]{algpseudocode}
\usepackage{fvextra}
\usepackage[most]{tcolorbox}
\definecolor{pcSys}{HTML}{6A4FB3}\definecolor{pcUser}{HTML}{2C7A7B}\definecolor{pcCanvas}{HTML}{D9661F}
\definecolor{pcDiag}{HTML}{C0392B}\definecolor{pcExec}{HTML}{8A6D1F}\definecolor{pcDet}{HTML}{5B6170}
\definecolor{pcTok}{HTML}{4A6FA5}\definecolor{pcMask}{HTML}{3B6FB6}\definecolor{pcMaskBg}{HTML}{DBE7F6}

\tcbset{ppsrc/.style={overlay={\node[anchor=east,font=\sffamily\tiny\itshape,text=black!55,fill=white,inner xsep=2pt,inner ysep=1pt] at ([xshift=-3mm]frame.north east){from Plan-and-Patch};}}}
\newtcolorbox{promptbox}[3][]{enhanced,colback=#2!3!white,colframe=#2!65!black,boxrule=0.5pt,arc=2.2mm,
  left=3pt,right=3pt,top=7pt,bottom=2pt,fonttitle=\sffamily\bfseries\scriptsize,coltitle=white,colbacktitle=#2!80!black,
  title={#3},attach boxed title to top left={xshift=3mm,yshift=-2.2mm},boxed title style={arc=1.3mm,boxrule=0pt},
  before skip=3pt,after skip=4pt,#1}

\input{macros}

\title{\method{}: Rethinking Planning for Diffusion Language Agents}

\author{
  Chengwei Zhou\textsuperscript{1,*}\quad
  Zhaoyan Jia\textsuperscript{2,*}\quad
  Massoud Pedram\textsuperscript{2} \quad
  Gourav Datta\textsuperscript{1} \\
  \textsuperscript{1}Case Western Reserve University, Cleveland, USA \\
  \textsuperscript{2}University of Southern California, Los Angeles, USA \\
  {\small\textsuperscript{*}Equal contribution.}
}

\begin{document}
\maketitle

\input{sections/abstract}
\input{sections/intro}
\input{sections/method}
\input{sections/experiments}
\input{sections/related}
\input{sections/conclusion}

\section*{Limitations}
\input{sections/limitations}


\bibliography{custom}

\appendix
\raggedbottom
\input{sections/appendix}

\end{document}

%% file: macros.tex
\newcommand{\method}{\textsc{Sketch-and-Act}}   
\newcommand{\pp}{Plan-and-Patch}
\newcommand{\keepfix}{\textsc{KEEP/FIX}}

%% file: sections/abstract.tex
\begin{abstract}
A diffusion language agent can rewrite a mistaken step in a plan. But what should it write if execution reveals only that its guess was wrong?
Across three embodied environments, we attribute 159 of 220 failed initial plans from \pp{} to arguments chosen before evidence was available. In 137 of these cases, execution never revealed a valid replacement. Whether a detector or a reference plan selects where to edit, one repair round recovers at most 20.4\% of those failures.
We introduce \method{}, a planning paradigm for diffusion language agents. We use successful replays to train the planner to represent deferred arguments as shared variables. The sketch guides the search for evidence. The agent checks proposed values against observations and substitutes each accepted value throughout the plan.
On ALFWorld, ScienceWorld, and BabyAI, \method{} with selective revision improves final success over \pp{} by 23.9, 12.2, and 17.0 percentage points under the same limit of three repair rounds, each significant under an exact McNemar test ($p<0.05$). Especially on ALFWorld, a single attempt reaches 83.6\% and revision raises it to 99.3\%. A dLLM suits this paradigm well: it sketches, binds, and revises with 79--87\% fewer sequential planner forward passes than an autoregressive implementation trained on the same sketches, a $1.5$--$2.7\times$ end-to-end speedup.
\end{abstract}

%% file: sections/intro.tex
\section{Introduction}
\label{sec:intro}

\begin{figure}[t]
    \centering
    \includegraphics[width=0.95\columnwidth]{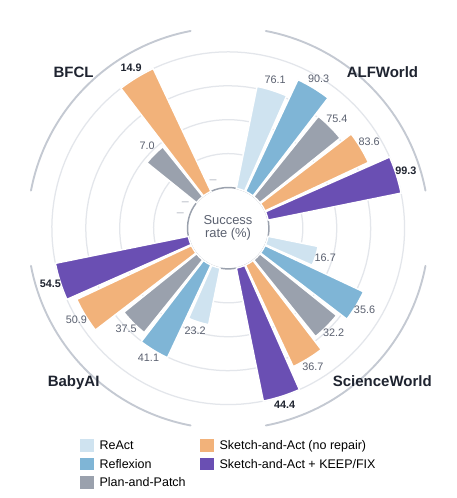}
    \vspace{-2mm}
    \caption{Final success rate (\%) on four benchmarks. Bar lengths are normalized by the best system on each benchmark; the numbers are the success rates. \pp{} and Reflexion use up to three repair rounds or retries. On BFCL, \method{} is evaluated without \keepfix{}, and ReAct and Reflexion were not run (--).}
    \label{fig:teaser}
    \vspace{-3mm}
\end{figure}

\begin{figure*}[t]
    \centering
    \includegraphics[width=\textwidth]{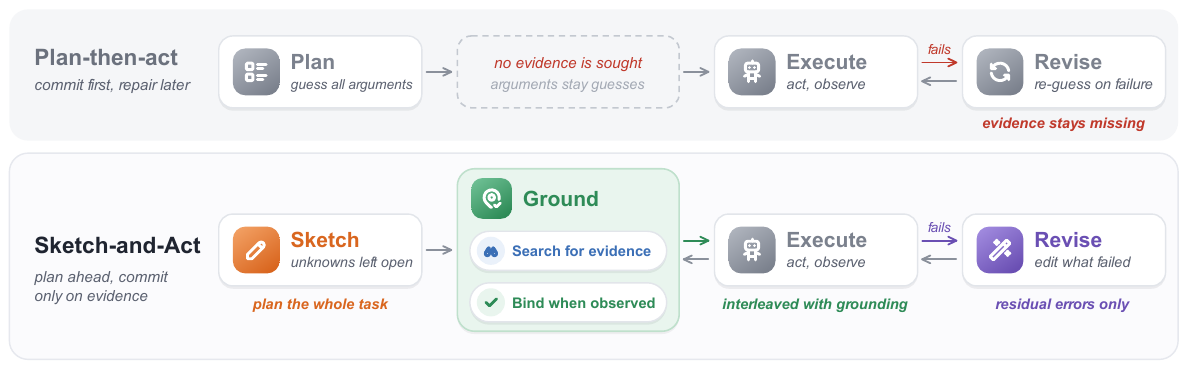}
    \vspace{-6mm}
    \caption{\pp{} chooses concrete arguments before execution. \method{} records which actions must share an argument and binds them together once the agent observes a valid value.}
    \label{fig:paradigm}
    \vspace{-4mm}
\end{figure*}

Suppose a household agent must put a clean mug on a shelf. Before taking its first action, the agent already knows that the mug it puts on the shelf must be the \emph{same mug} it picks up and cleans. Yet from the doorway it may have no way to tell \emph{which mug} that will be, or where to find it. A good plan should preserve this dependency while leaving the choice of mug open.

This distinction complicates a familiar question in language agents. How far ahead should an agent plan under partial observability \citep{huang2026commitment}? An agent that chooses one action at a time can use fresh observations at every step \citep{yao2023react}. Writing an explicit plan lets the agent coordinate actions over a longer horizon \citep{erdogan2025planandact}. These benefits can coexist even within a single action. The agent can plan the final placement now and choose its argument later. This suggests a finer question: \emph{Which decisions within a plan can the agent already make, and which should wait for evidence?}

Why not let the agent guess and repair the plan if the guess fails \citep{sun2023adaplanner,prasad2024adapt}? This strategy is especially appealing for masked diffusion language models (dLLMs). In \pp{} \citep{kumar2026planandpatch}, a dLLM can rewrite a selected region of a failed plan while keeping the surrounding steps intact. Suppose the agent looks for the mug in a cupboard and finds it empty. Even if the repairer knows exactly which argument to replace, what should it write instead? The agent's guess determined where it looked. Its observations may rule out the cupboard without ever revealing the mug on the counter.

We examine how often this happens in 220 failed initial plans from \pp{} on ALFWorld, ScienceWorld, and BabyAI (Section~\ref{sec:pilot}). Given the plans, execution histories, and reference trajectories, we classify 159 failures as \emph{premature commitments} to argument values. In 137 of these, the history still lacks a valid replacement when repair begins. One round of repair recovers 20.4\% of these 137 failures when a detector selects the region to edit and 15.3\% when the reference plan selects it, and further rounds bring diminishing returns (Appendix~\ref{app:rounds}).

What happens if we change what the repairer sees? In a separate intervention on ALFWorld failures with missing evidence, adding reference actions and observations up to the point where they reveal the missing values raises recovery from 37.0\% to 71.4\%. The same intervention leaves recovery unchanged on BabyAI. Evidence can make an error much easier to correct, but the agent must still interpret it and act on it. This motivates giving the agent a way to seek evidence \emph{before} it executes an action that depends on a guess.

We introduce \method{}, a planning paradigm for diffusion language agents (Figure~\ref{fig:paradigm}). Classical planners have long used unbound variables \citep{penberthy1992ucpop,olawsky1990deferred}, and tool-use agents can pass the result of one call to another \citep{xu2023rewoo,kim2024llmcompiler}. Successful reference plans specify the arguments needed for execution, and their replays show when observations support a binding. We construct sketch targets by replacing selected arguments whose values are unknown initially with shared variables. In the mug example, the resulting sketch links pickup, cleaning, and placement through one variable and leaves the acquisition location open as well.

We use the same infilling capability that supports repair to help the agent gather evidence before it acts on an uncertain argument. If the mug has yet to be seen when the plan calls for it, the dLLM can fill in a search destination, then use the resulting observations to propose a specific mug. The agent checks the proposal against the observations and propagates the accepted value to every use of the variable, all the way to placement. In tool use, an earlier API call can supply the required value directly. If an embodied task still fails because the actions are out of order, the plan itself needs revision. We train \keepfix{} on the sketching agent's own failures to flag tokens in parallel and use the dLLM to rewrite the selected spans together.

Across ALFWorld, ScienceWorld, and BabyAI, \method{} solves more tasks on its first attempt than \pp{} does with up to three repair rounds, and with revision its final gains of 23.9, 12.2, and 17.0 points are significant in all three environments. On ALFWorld, the largest gains come from leaving both the object's identity and its location open. The same principle extends to multi-turn function calling on BFCL, where the agent can wait for an earlier call to supply a missing argument.


%% file: sections/method.tex
\begin{figure*}[t]
    \centering
    \includegraphics[width=\textwidth]{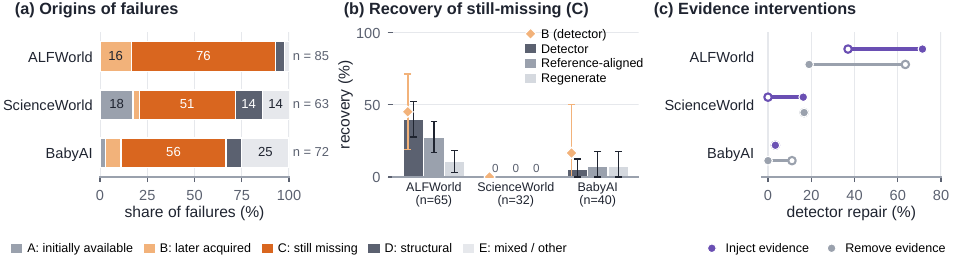}
    \caption{
    220 failed initial plans of \pp{}.
    \textbf{(a)} Root causes (categories A--E are defined in the text).
    \textbf{(b)} One-round recovery of C failures by repair
    strategy (95\% bootstrap intervals); diamonds: detector on B.
    \textbf{(c)} Detector recovery before (open) and after
    (filled) adding or removing evidence.
    }
    \label{fig:pilot}
    \vspace{-3mm}
\end{figure*}

\section{What Does a Plan Commit To?}
\label{sec:problem}

The instruction to put away a clean mug specifies a dependency across actions. If pickup, cleaning, and placement refer to objects $v_1,v_2,v_3$, the agent knows that $v_1=v_2=v_3$. It can express this constraint before it has seen a single mug. Writing a concrete plan also requires choosing a value for $v_1$. We ask what happens when the agent makes both decisions at once.

\paragraph{Explicit plans and execution.}
\label{sec:background}
Given a task goal $g$, an initial observation $o_0$,
and an action grammar $\mathcal{A}$, a language model
planner generates a structured plan
$
    \pi_0 = \mathcal{P}_{\theta}(g,o_0,\mathcal{A}).
$
Following \pp{} \citep{kumar2026planandpatch}, a plan
consists of subgoals with natural language intents and
executable steps. Each step is represented as
$s_i=(u_i,\mathbf{v}_i,\hat{o}_i)$, where $u_i$ is the
action type, $\mathbf{v}_i$ its arguments, and
$\hat{o}_i$ the expected observation.
A fixed executor LLM translates each step into an
admissible environment action, yielding an execution history
$
    H_t=(o_0,a_1,o_1,\ldots,a_t,o_t),
$
where $a_t$ and $o_t$ denote the executed action and
resulting observation, respectively.

\paragraph{When does a choice become justified?}
In a fully instantiated plan, the planner chooses every argument from $g$ and $o_0$. We call a choice a \emph{premature commitment} when the available information does not establish a valid value. A guess can succeed by chance. If it fails, the agent can draw on $H_t$ to revise it, but the actions taken under that guess determine which observations enter $H_t$.

\paragraph{What can repair change?}
A masked diffusion language model (dLLM) can update several positions in one forward pass. In a plan, these positions can span multiple actions while the intervening text stays fixed.
Given a plan token sequence $x$ and a set of masked
positions $\mathcal{M}$, the model generates
\vspace{-2mm}
\begin{equation}
    x'_{\mathcal{M}}
    \sim p_{\theta}
    (x_{\mathcal{M}}\mid
    x_{\overline{\mathcal{M}}},g,H),
    \vspace{-2mm}
\end{equation}
where $x_{\overline{\mathcal{M}}}$ denotes the
preserved plan content.
\pp{} uses this operation after failure. Selecting $\mathcal{M}$ tells the model \emph{where} to edit. Whether the history $H$ tells it \emph{what} to write is an empirical question.

\begin{figure*}[t]
    \centering
    \includegraphics[width=\textwidth]{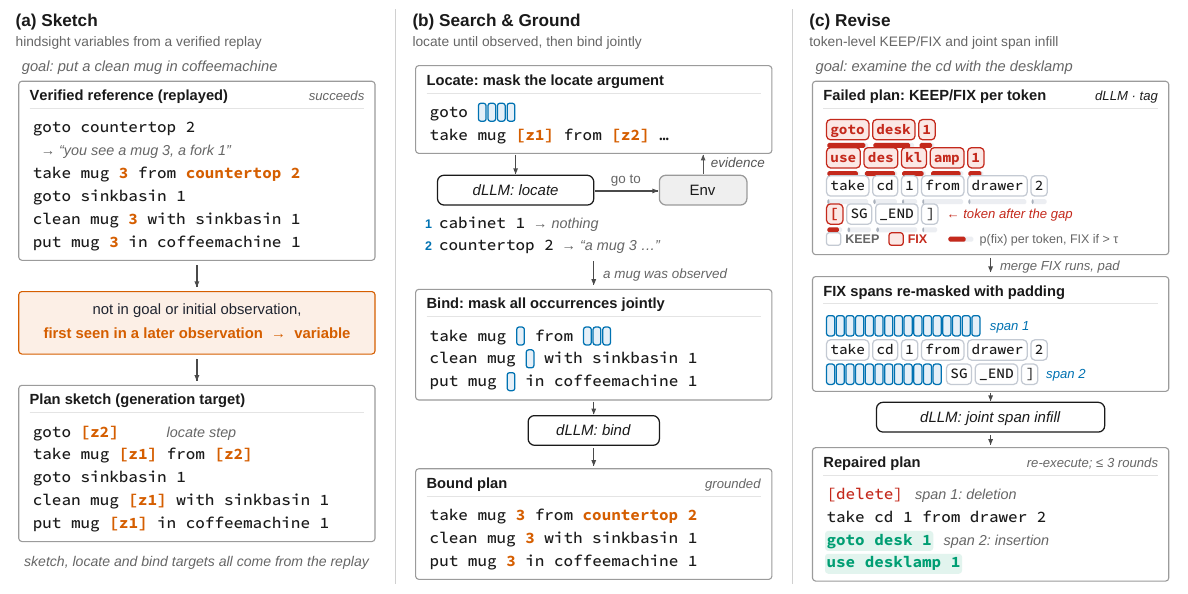}
    \caption{
    Overview of \method{} on an ALFWorld task.
    \textbf{(a) Sketch:} defer observation-dependent
    arguments using shared variables, here an entity
    variable $z_1$ (the mug) and the location variable
    $z_2$ where it is acquired.
    \textbf{(b) Ground:} acquire missing evidence
    and bind unresolved variables.
    \textbf{(c) Revise:} diagnose and jointly infill
    selected plan spans to correct residual errors.
    }
    \label{fig:overview}
    \vspace{-4mm}
\end{figure*}

\section{Does Failure Reveal the Fix?}
\label{sec:pilot}

An empty cupboard rules out one location for the mug. It may leave every other location plausible. We test how often failed executions leave this ambiguity unresolved, whether selecting a better edit region helps, and how repair changes when we alter the available evidence.

\paragraph{Classifying failures by evidence availability.}
We study 220 failed first attempts by \pp{} with generated plans across ALFWorld \citep{shridhar2021alfworld}, ScienceWorld \citep{wang2022scienceworld}, and BabyAI \citep{chevalier2019babyai}. Three further BabyAI attempts ended in environment errors before planning. Each failure received one root cause from the goal, plan, execution history, and reference trajectory, without access to repair outcomes: LLM annotators proposed the labels under a written protocol, and an author checked every label against its case. References that failed replay in ScienceWorld or BabyAI served only as hints (Appendix~\ref{app:taxonomy}).

For a wrong argument, we ask when the agent had enough evidence to choose a valid value. It may have been available initially (A), appeared during execution (B), or remained unavailable at repair time (C). Categories B and C capture premature commitments. We label missing, extra, or misordered actions and invalid dependencies as structural errors (D), and group mixed causes, executor deviations, and unresolved cases under (E). Two independent LLM annotation passes agree on the distinction between B+C and the remaining cases for 93.6\% of failures.

\paragraph{What does execution reveal?}
Annotators attribute 159 of 220 failures (72.3\%) to premature commitments, accounting for 92.9\% of failures in ALFWorld, 54.0\% in ScienceWorld, and 63.9\% in BabyAI (Figure~\ref{fig:pilot}a). Purely structural errors account for 5--14\%. Of those 159 failures, only 22 executions reveal a valid replacement. In the remaining 137 (86.2\%), repair begins with the argument still unresolved.

\paragraph{Can better localization compensate?}
We hold the failed plan and history fixed and allow one repair round. We select the edit region with the Qwen3-8B detector from \pp{}, select it by alignment to the reference, or regenerate the entire plan. On the 137 category C failures, these strategies recover 20.4\%, 15.3\%, and 7.3\%, respectively (Figure~\ref{fig:pilot}b). The detector recovers 40.0\% on ALFWorld, 0\% on ScienceWorld, and 5.0\% on BabyAI. On category B, it recovers 33.3\% overall, but the small sample and overlapping intervals limit this comparison. Further rounds help with diminishing returns: on ALFWorld, three rounds raise detector-guided success from 32.1\% to 60.4\%, with 0.7 points from the third (Appendix~\ref{app:rounds}).

\paragraph{What if we change the history?}
We next vary the repair context for the same failed plans. We group failures independently of the root-cause labels by checking whether the failed run revealed every value first observed after $o_0$ in the reference. We exclude references with no such values (Appendix~\ref{app:evidence}).

When values are missing, we add the reference actions and observations up to each revealing observation. Detector recovery rises from 37.0\% to 71.4\% on ALFWorld and from 0\% to 16.3\% on ScienceWorld, but stays at 3.4\% on BabyAI. This intervention supplies route guidance along with the values. In the complementary test, we remove revealing observations from histories with complete evidence. Recovery falls from 63.5\% to 19.0\% on ALFWorld and from 11.1\% to 0\% on BabyAI, and remains at 16.7\% on ScienceWorld (Figure~\ref{fig:pilot}c).

These results motivate three design choices. A sketch preserves dependencies while leaving unsupported values open. Grounding uses those open arguments to guide the search for evidence. Revision handles errors that persist even after grounding, such as actions in the wrong order.

\section{\method{}: Acting on a Partial Plan}
\label{sec:method}

\method{} addresses the evidence gap in Section~\ref{sec:pilot} by leaving some arguments unresolved until the agent needs them. A single dLLM backbone with role-specific adapters generates the sketch, proposes search actions and bindings, and revises failed plans (Figure~\ref{fig:overview}).

\label{sec:paradigm}

The initial sketch encodes the mug dependency $v_1=v_2=v_3$ by using the same variable in the pickup, cleaning, and placement steps. The controller resolves that variable when the first action needs it. Let $\mathcal B_t$ map variables to accepted values. Before executing step $s_i$, the controller finds the unresolved variables in its action and arguments,
\begin{equation}
    U_i=\operatorname{Vars}(u_i,\mathbf v_i)
    \setminus\operatorname{dom}(\mathcal B_t).
    \label{eq:plan_update}
\end{equation}
When $U_i$ is empty, the executor can act. Otherwise, the controller uses observations to resolve the required variables first. This trigger depends on the executable fields, so a variable appearing only in $\hat o_i$ does not initiate search.

When revision is enabled, a failed run is eligible for repair once all variables are bound and the interaction and repair budgets allow another attempt. Reaching the current step cap ends the run. A subsequent attempt gets a fresh allotment in environments with per-run budgets (Section~\ref{sec:experiments}). If a required variable remains unresolved after grounding, the agent stops. Appendix~\ref{app:pseudocode} gives the full execution loop.

\subsection{Sketching Action Dependencies}
\label{sec:sketch}

To give the controller these deferred choices, the planner generates a sketch in the structured format. Each argument can be concrete or a variable,
\begin{equation}
    \tilde{\pi}_0 =
    \mathcal{P}_{\theta}(g,o_0,\mathcal{A}),
    \quad
    \tilde{v}_{i,j}\in\mathcal{V}\cup\mathcal{Z},
\end{equation}
where $\mathcal{V}$ is the set of concrete values and $\mathcal{Z}$ the set of unresolved variables. Each variable $z_k=(k,\tau_k)$ has an identifier $k$ and a type $\tau_k$ with value domain $\mathcal{V}_{\tau_k}$, inferred from the action schema or plan context. Reusing an identifier ties together every occurrence of the same argument. Variables can also depend on one another, such as the mug ($z_1$) and the location where it is acquired ($z_2$) in Figure~\ref{fig:overview}a.

An acquisition step can leave its destination unresolved, indicating where the controller may need to search. Section~\ref{sec:training} explains how we train the planner to generate these sketches.

\subsection{Grounding Arguments During Execution}
\label{sec:grounding}

When the next step needs an unresolved variable, the controller first checks the observations for a candidate. If the agent has already seen a suitable mug, it can propose a binding immediately. Otherwise, it needs to gather more evidence.

\paragraph{Acquiring evidence.}
An earlier step, such as an API call, can supply the required value during normal execution. When the sketch calls for exploration, the \emph{locate} adapter proposes the next search action using the variable $z_k$, the current sketch $\tilde{\pi}_t$, and the history $H_t$,
\begin{equation}
    a_t^{\mathrm{search}}
    \sim q_\theta(a\mid z_k,\tilde{\pi}_t,H_t).
\end{equation}
The adapter infills the next search action at the acquisition step. Each executed search action adds an observation, which can supply a candidate for binding.

\paragraph{Proposing a binding.}
When the observations contain a candidate, the \emph{bind} adapter proposes values for $z_k$ and any variables resolved together with it, denoted by $\mathcal{Z}_k$. Let $\mathcal{I}_k$ be all positions of those variables in the current plan. We mask those positions and jointly infill them given the remaining plan, the goal, and the history,
\begin{equation}
    \hat{x}_{\mathcal{I}_k}
    \sim p_{\theta_{\mathrm{bind}}}
    (x_{\mathcal{I}_k}\mid
    x_{\overline{\mathcal{I}_k}},g,H_t).
\end{equation}
The controller reads each variable's first predicted occurrence as its candidate value.

\paragraph{Checking and propagating a binding.}
The controller checks each prediction before updating the plan. A candidate $v$ for $z_k$ is accepted only if
\begin{equation}
    C(z_k,v,H_t,\mathcal{B}_t)=1,
\end{equation}
where $C$ checks support in the eligible observations and applies environment-specific constraints. When a check fails, the controller can use an observation-supported fallback or continue gathering evidence. Appendix~\ref{app:grounding_protocol} specifies search actions, bindings, checks, and fallbacks by benchmark.

The controller adds the accepted values to the binding map,
\begin{equation}
    \mathcal{B}_{t+1}
    =
    \mathcal{B}_t
    \cup
    \{z\mapsto v_z\mid z\in\mathcal{Z}_k\},
\end{equation}
and substitutes $v_z$ at every occurrence of $z$, so all dependent actions use the same value. Once all variables required by the waiting step have been bound, the executor can act. Completed locate steps retain their executed navigation for retries. An accepted value can still be wrong for the task. For example, seeing an animal establishes its presence, while choosing the longest-lived animal also requires knowledge of its lifespan.

\subsection{Revising a Failed Plan}
\label{sec:keepfix}

After grounding, a run can still fail because the agent chose an unsuitable value or ordered actions incorrectly. For example, binding all actions to the same mug cannot fix a plan that attempts to clean it before picking it up. Such residual errors require revising the plan itself. Correcting failed training plans with successful trajectory often reveals edits across subgoals or missing content. We design \keepfix{} to identify the affected positions and rewrite several spans together, with room for insertions.

\paragraph{Parallel token-level diagnosis.}
The diagnosis adapter reads the entire failed plan $x=(x_1,\ldots,x_N)$ and the evidence of failure, including the goal, accumulated execution history $H$, and discrepancy between expected and actual observations. In one forward pass, it computes a revision probability $p_i$ at each position by normalizing the logits for \texttt{keep} and \texttt{fix}. Positions with $p_i>\tau$ are marked \textsc{fix}, subject to a maximum editing fraction $\beta$. The controller merges nearby marked positions into spans for the repair adapter.

\paragraph{Joint variable-length span infilling.}
Given the diagnosed spans $\mathcal{S}=\{[a_j,b_j)\}_{j=1}^{J}$, the controller replaces each span with a padded mask sequence to make room for longer replacements. The repair adapter infills all spans jointly, so edits in different actions can depend on each other,
\begin{equation}
    \hat{x}_{\mathcal{S}}
    \sim p_{\theta_{\mathrm{rev}}}
    (x_{\mathcal{S}}\mid
    x_{\overline{\mathcal{S}}},g,H),
\end{equation}
where $x_{\overline{\mathcal{S}}}$ is the plan content kept visible. Each replacement ends at its first \texttt{[delete]} token, allowing the edited span to grow, shrink, or disappear. The revised plan is used in the next attempt, and the controller retains the accumulated history for later repairs. Appendix~\ref{app:calib} describes span construction, padding, and calibration.

\subsection{Training the dLLM}
\label{sec:training}

We fine-tune LoRA adapters on a shared dLLM backbone and select a checkpoint for each role. Successful replays provide targets for sketch generation and grounding. Pairing failed plans with those references provides supervision for diagnosis and repair.

\paragraph{Hindsight variable supervision.}
\label{sec:hindsight}
To fine-tune the dLLM to generate sketches, we construct targets from verified reference plans. We select arguments to defer from values $v\notin K_0$, where $K_0$ contains the values treated as known at planning time. The selection rules depend on the environment (Appendix~\ref{app:envs}).

We replace each identified value with a shared variable. In spatial environments, its acquisition location also becomes a variable, and the preceding navigation collapses into one acquisition step. The resulting sketch $\tilde{\pi}^\star$ is the generation target.

\paragraph{Grounding supervision.}
The replay also supplies masked-infilling targets for grounding. When search is used, \emph{locate} learns to predict the next reference navigation action from the evidence so far. For \emph{bind}, the target is a deferred value supported by the observations supplied with the example. For a binding request before step $i$, the ScienceWorld data pipeline retains the example only if
\begin{equation}
    \operatorname{Grounded}(v, O^\star_{<i})=1,
\end{equation}
where $O^\star_{<i}=(o_0,\ldots,o_{i-1})$ is the available observation prefix of the reference replay. This filter controls which variables provide binding supervision (Appendix~\ref{app:envs}).

\paragraph{Alignment-based revision supervision.}
The diagnosis adapter learns which tokens to edit, and the repair adapter learns what to write in their place. For each failed plan, we select its nearest replay-verified reference by token edit distance. Exact alignment labels substituted or deleted tokens \textsc{fix}. For a pure insertion, we mark the following token \textsc{fix} so the target span can include the insertion followed by that token. The aligned reference text supplies the replacement for each padded span.

\paragraph{Policy-matched failure supervision.}
\label{sec:onpolicy}
The errors the repairer sees depend on which planner produced the failed plan. A fully instantiated planner may fail because it guessed the wrong location, whereas a sketching agent can bind the correct location and still put the actions in the wrong order. To match the kinds of failure that arise at test time, we run the trained sketching agent on training tasks, collect its failed instantiated plans and histories, and apply the same alignment procedure. We call this \emph{on-policy} supervision and use \emph{off-policy} for failures collected from the fully instantiated planner. Both variants use supervised fine-tuning (Appendices~\ref{app:data}, \ref{app:training}, and~\ref{app:impl}).

%% file: sections/experiments.tex
\section{Experiments and Analysis}
\label{sec:experiments}

\subsection{Experimental Setup}
\label{sec:setup}

\paragraph{Embodied tasks.}
We evaluate on 134 out-of-distribution ALFWorld games and the AgentBoard splits of ScienceWorld (90 tasks) and BabyAI (112 tasks) \citep{shridhar2021alfworld,ma2024agentboard,wang2022scienceworld,chevalier2019babyai}. We report task success (SR) and progress (PR), together with wall-clock time and environment steps.

\paragraph{Systems and budgets.}
The planning systems share a DreamReasoner-8B planner backbone \citep{dreamreasoner} and Qwen3-8B executor \citep{yang2025qwen3}. We compare \method{} with and without on-policy \keepfix{}, and \pp{} \citep{kumar2026planandpatch} with its original repairer or \keepfix{} trained on failures of the fully instantiated planner. We reproduce \pp{} with LoRA adapters trained on our replay-verified data and extend the protocol to ScienceWorld, BabyAI, and BFCL. We run ReAct and Reflexion \citep{yao2023react,shinn2023reflexion} with Qwen3-8B without fine-tuning, following \citet{lu2026bitter}. Planning systems with repair get up to three repair rounds and the full history. On ALFWorld, \method{} shares a 60-step cap across all attempts on a task, while the \pp{} variants receive 60 steps per attempt. On ScienceWorld and BabyAI, both methods receive 30 steps per attempt. Search counts toward the cap (Appendix~\ref{app:setup}).

\subsection{Task Performance}
\label{sec:results}

\begin{table*}[t]
\centering
\fontsize{7pt}{6pt}\selectfont
\setlength{\tabcolsep}{8pt}
\renewcommand{\arraystretch}{1.05}
\begin{tabular}{@{}l|cccc|cc|cc}
\toprule
& \multicolumn{4}{c|}{SR (\%) after repair round} & \multicolumn{2}{c|}{Final (\%)} & \multicolumn{2}{c}{Cost per task} \\
\cmidrule(lr){2-5}\cmidrule(lr){6-7}\cmidrule(lr){8-9}
System & 0 & 1 & 2 & 3 & SR & PR & Time (s) & Env steps \\
\midrule
\multicolumn{9}{@{}l}{\textit{ALFWorld (134 games)}}\\
ReAct~\citep{yao2023react} & 76.1 & -- & -- & -- & 76.1 & -- & 27.2 & 25.3 \\
Reflexion~\citep{shinn2023reflexion} & 76.1 & 88.1 & 89.6 & 90.3 & 90.3 & -- & 79.2 & 44.0 \\
\pp{}~\citep{kumar2026planandpatch} & 36.6 & 64.9 & 73.1 & 75.4 & 75.4 & 81.7 & 32.7 & 13.1 \\
\pp{} + \keepfix{} & 32.8 & 61.2 & 74.6 & 75.4 & 75.4\dlt{$\pm$0.0} & \cellcolor{DegOrange!10}79.7\dlt{$-$2.0} & \cellcolor{ImpGreen!25}\textbf{25.7}\dlt{$-$7.0} & \cellcolor{DegOrange!12}13.7\dlt{+0.6} \\
\method{} (no repair) & 83.6 & -- & -- & -- & \cellcolor{ImpGreen!17}83.6\dlt{+8.2} & \cellcolor{ImpGreen!19}93.1\dlt{+11.4} & \cellcolor{ImpGreen!17}29.0\dlt{$-$3.7} & \cellcolor{ImpGreen!37}\textbf{8.4}\dlt{$-$4.7} \\
\method{} + \keepfix{} (on-policy) & 83.6 & 98.5 & 99.3 & 99.3 & \cellcolor{ImpGreen!33}\textbf{99.3}\dlt{+23.9} & \cellcolor{ImpGreen!26}\textbf{99.8}\dlt{+18.1} & \cellcolor{ImpGreen!15}29.9\dlt{$-$2.8} & \cellcolor{ImpGreen!32}9.2\dlt{$-$3.9} \\
\midrule
\multicolumn{9}{@{}l}{\textit{ScienceWorld (90 tasks)}}\\
ReAct~\citep{yao2023react} & 16.7 & -- & -- & -- & 16.7 & 47.9 & \textbf{50.3} & 19.8 \\
Reflexion~\citep{shinn2023reflexion} & 16.7 & 27.8 & 33.3 & 35.6 & 35.6 & \textbf{71.1} & 215.9 & 66.7 \\
\pp{}~\citep{kumar2026planandpatch} & 30.0 & 32.2 & 32.2 & 32.2 & 32.2 & 61.0 & 110.6 & 23.8 \\
\pp{} + \keepfix{} & 32.2 & 34.4 & 34.4 & 35.6 & \cellcolor{ImpGreen!16}35.6\dlt{+3.3} & \cellcolor{ImpGreen!10}62.7\dlt{+1.7} & \cellcolor{ImpGreen!9}109.2\dlt{$-$1.4} & \cellcolor{DegOrange!22}28.0\dlt{+4.2} \\
\method{} (no repair) & 36.7 & -- & -- & -- & \cellcolor{ImpGreen!19}36.7\dlt{+4.4} & \cellcolor{ImpGreen!11}63.0\dlt{+2.0} & \cellcolor{ImpGreen!41}64.3\dlt{$-$46.3} & \cellcolor{ImpGreen!46}\textbf{12.4}\dlt{$-$11.4} \\
\method{} + \keepfix{} (on-policy) & 37.8 & 43.3 & 44.4 & 44.4 & \cellcolor{ImpGreen!38}\textbf{44.4}\dlt{+12.2} & \cellcolor{ImpGreen!12}64.0\dlt{+3.0} & \cellcolor{DegOrange!13}117.0\dlt{+6.4} & \cellcolor{DegOrange!28}29.7\dlt{+5.9} \\
\midrule
\multicolumn{9}{@{}l}{\textit{BabyAI (112 tasks)}}\\
ReAct~\citep{yao2023react} & 23.2 & -- & -- & -- & 23.2 & 35.9 & 48.9 & 25.0 \\
Reflexion~\citep{shinn2023reflexion} & 23.2 & 33.9 & 39.3 & 41.1 & 41.1 & 52.4 & 227.2 & 83.2 \\
\pp{}~\citep{kumar2026planandpatch} & 33.0 & 35.7 & 37.5 & 37.5 & 37.5 & 45.7 & 15.2 & \textbf{6.9} \\
\pp{} + \keepfix{} & 30.4 & 36.6 & 38.4 & 39.3 & \cellcolor{ImpGreen!12}39.3\dlt{+1.8} & \cellcolor{DegOrange!9}45.4\dlt{$-$0.3} & \cellcolor{ImpGreen!10}\textbf{14.8}\dlt{$-$0.4} & \cellcolor{DegOrange!23}8.2\dlt{+1.3} \\
\method{} (no repair) & 50.9 & -- & -- & -- & \cellcolor{ImpGreen!37}50.9\dlt{+13.4} & \cellcolor{ImpGreen!33}60.1\dlt{+14.4} & \cellcolor{DegOrange!10}15.6\dlt{+0.4} & \cellcolor{DegOrange!31}8.9\dlt{+2.0} \\
\method{} + \keepfix{} (on-policy) & 50.9 & 52.7 & 53.6 & 54.5 & \cellcolor{ImpGreen!44}\textbf{54.5}\dlt{+17.0} & \cellcolor{ImpGreen!41}\textbf{64.3}\dlt{+18.6} & \cellcolor{DegOrange!41}21.4\dlt{+6.2} & \cellcolor{DegOrange!48}14.0\dlt{+7.1} \\
\bottomrule
\end{tabular}
\caption{Embodied results. Round 0 is the first attempt. Final SR is cumulative; PR uses the final run. Costs are per-task means across all rounds. Bold marks the best final and cost values per environment. Subscripts show differences from \pp{}.}
\label{tab:main}
\end{table*}

\paragraph{First-attempt success.}
On all three embodied benchmarks, \method{} without repair has a higher first-attempt success rate than every baseline at round~0 (Table~\ref{tab:main}). Its first-attempt success also exceeds the final success of \pp{} by 8.2, 4.4, and 13.4 points on ALFWorld, ScienceWorld, and BabyAI, respectively.

The first-attempt gains reflect how the agent resolves deferred arguments during execution. Sketch-guided search finds evidence for the next action, joint binding assigns a value across all dependent steps, and the grounding check screens proposed values against observations.

\paragraph{Performance with revision.}
With on-policy \keepfix{}, \method{} attains the highest final success in Table~\ref{tab:main} in all three environments. It recovers 21 of 22 initial ALFWorld failures. Final gains over \pp{} are 23.9, 12.2, and 17.0 points and reach nominal significance in paired tests (Appendix~\ref{app:significance}). Gains are concentrated on tasks with reference-derived hidden values (Appendix~\ref{app:hidden}). The ScienceWorld lead over \pp{} widens under native simulator scoring (Appendix~\ref{app:native_scoring}).

\paragraph{Multi-turn function calling.}
\label{sec:bfcl}

We evaluate on all 800 multi-turn entries of BFCL v4 using the official checker \citep{patil2025bfcl}. \method{} binds missing arguments from earlier call results within a user turn and runs without \keepfix{}. \pp{} repairs after call errors by reusing the successful prefix from a cache and executing the remaining calls on the live state (Appendix~\ref{app:bfcl}).

\begin{table}[t]
\centering
\small
\setlength{\tabcolsep}{3pt}
\resizebox{\columnwidth}{!}{%
\begin{tabular}{@{}lccccc ccc@{}}
\toprule
& \multicolumn{5}{c}{All 800 entries} & \multicolumn{3}{c}{Sample of \citet{lu2026bitter}} \\
\cmidrule(lr){2-6}\cmidrule(l){7-9}
System & Base & MFunc & MParam & Long & Mean & Std. & Chal. & Avg. \\
\midrule
Qwen3-8B$^\ddagger$ & -- & -- & -- & -- & -- & 20.0 & 10.0 & 12.5 \\
Dream-7B$^\ddagger$ & -- & -- & -- & -- & -- & 0.0 & 0.0 & 0.0 \\
\midrule
\pp{} & 8.5 & 8.0 & 4.5 & 7.0 & 7.0 & 8.0 & 6.0 & 6.5 \\
\method{} (no repair) & 19.5 & 15.0 & 11.0 & 14.0 & 14.9 & 18.0 & 13.3 & 14.5 \\
\bottomrule
\end{tabular}}
\caption{BFCL multi-turn accuracy (\%). Left: v4 (200 entries per category). Right: the v3 sample of \citet{lu2026bitter} (50 per category). Std. is base; Chal. averages the other categories; Mean and Avg. average all four. $^\ddagger$Published scores from a separate agent framework. Versions and protocols are in Appendix~\ref{app:envs}.}
\label{tab:bfcl}
\end{table}

\method{} scores 14.9\% overall versus 7.0\% for \pp{}, with gains in all four v4 categories. On the v3 sample of \citet{lu2026bitter}, it scores 14.5\% versus 6.5\% (Table~\ref{tab:bfcl}). \method{} issues 28 calls that violate a function signature versus 1{,}148 for \pp{} (Appendix~\ref{app:bfcl_fail}). The planners differ in their training mixtures and checkpoint selection, which can also affect BFCL results (Appendix~\ref{app:bfcl}).

\subsection{Interaction and Latency}
\label{sec:budget}

Table~\ref{tab:main} averages time and steps over all tasks, including failures. The full \method{} uses fewer steps and less time than \pp{} on ALFWorld and incurs higher mean costs on ScienceWorld and BabyAI. Especially on BabyAI, \method{} averages 14.0 steps and 21.4\,s, compared with 6.9 steps and 15.2\,s for \pp{}. When \pp{} looks in a guessed location and finds it empty, the run can stop within a few steps. The agent then repairs the plan if another attempt is available. Such attempts contribute little to the average cost. \method{} spends more of its budget looking for evidence to bind missing arguments, including on tasks it ultimately fails to solve.

\begin{figure*}[t]
\centering
\includegraphics[width=\textwidth]{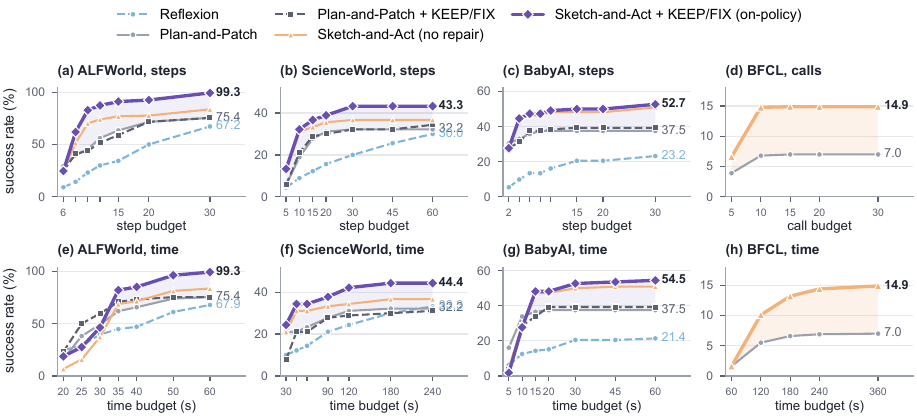}
\caption{Cumulative success under step or call budgets (top) and wall-clock budgets (bottom), with search and all attempts counted (seed 1). Shading compares \method{} with \pp{}. On BFCL, \method{} runs without repair, and a solved entry counts if all its live calls or total time fit the budget. Reflexion was evaluated on the embodied tasks.}
\label{fig:budget}
\vspace{-3mm}
\end{figure*}

Figure~\ref{fig:budget} compares success at matched cumulative step and time cutoffs, counting all attempts on a task. Compared with \pp{}, \method{} solves 82.8\% versus 45.5\% of ALFWorld tasks within ten steps and 34.4\% versus 23.3\% of ScienceWorld tasks within 60\,s. On BabyAI, it solves 47.3\% versus 35.7\% within six steps and 48.2\% versus 36.6\% within 15\,s. On BFCL, it solves 14.8\% versus 6.8\% within ten live calls. The ALFWorld curves also show the cost of planning before acting. Sketch generation takes 24.7\,s versus 17.1\,s for a complete plan, which helps explain the lead of \pp{} at the 25-second cutoff.

\subsection{Ablations and Error Analysis}
\label{sec:ablation}

\begin{figure*}[t]
\centering
\includegraphics[width=\textwidth]{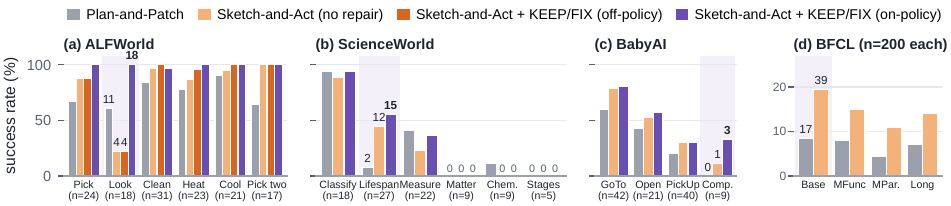}
\caption{Success by task type (seed 1). ScienceWorld uses task topics and BabyAI uses instruction types. BFCL multi-turn categories have their own scale and use \method{} without repair. Numbers above the shaded groups give solved-task counts. Off-policy repair was evaluated on ALFWorld only.}
\label{fig:pertype}
\end{figure*}

Appendices~\ref{sec:abl} presents detailed ablations isolating the contributions of individual design choices.

\paragraph{Residual failures.}
\label{sec:failures}
On ALFWorld, \method{} initially solves only 4 of 18 light tasks, often using the lamp before acquiring the object. On-policy repair recovers all 14 failures. The off-policy repairer, trained on failures of the fully instantiated planner, recovers none (Figure~\ref{fig:pertype}). Removing insertion padding or merging all edits into one span reduces final ALFWorld success from 99.3\% to 85.8\% or 85.1\%, respectively (Table~\ref{tab:ablation}).

On ScienceWorld, gains come primarily from lifespan tasks (15 of 27 solved versus 2 for \pp{}). On BabyAI, gains come mostly from navigation, opening, and pickup tasks.

\paragraph{Planner and repair efficiency.}
The diffusion implementation uses 79--87\% fewer sequential planner passes and is $1.5$--$2.7\times$ faster than the autoregressive implementation. Appendix~\ref{sec:planner_cost} compares their backbones and repair strategies.

%% file: sections/related.tex
\section{Related Work}
\label{sec:related}

\paragraph{Planning and repair.}
ReAct interleaves reasoning and action \citep{yao2023react}, and Reflexion uses feedback from failed attempts on later trials \citep{shinn2023reflexion}. Explicit plans support zero-shot reasoning \citep{wang2023planandsolve} and long-horizon execution \citep{erdogan2025planandact,singh2023progprompt,liang2023code}. Failed plans are refined from feedback \citep{sun2023adaplanner}, decomposed further \citep{prasad2024adapt}, or re-infilled in a detected region \citep{kumar2026planandpatch}. These planners fix concrete arguments before execution; \method{} leaves them open until observations support a binding.

\paragraph{Deferred arguments.}
\citet{huang2026commitment} study how far ahead an agent should commit under partial observability; we study which arguments within a plan to defer. Tool-use agents fill placeholders with earlier call results \citep{xu2023rewoo,kim2024llmcompiler}. Classical planners keep variables unbound \citep{fikes1971strips,penberthy1992ucpop} or resolve them through sensing or sampling \citep{olawsky1990deferred,knoblock1995sage,garrett2020pddlstream}. LLM-Planner grounds subgoals through search \citep{song2023llmplanner}, and LLM-Regress uses inferred affordances for lifted planning \citep{liu2025llmregress}. We instead learn which arguments to defer from replays of successful trajectories (Appendix~\ref{app:related}).

\paragraph{Diffusion language models and editing.}
Masked language models build on discrete diffusion \citep{austin2021d3pm} and unmask tokens iteratively \citep{sahoo2024mdlm,nie2025llada,ye2025dream}. DiffuPlan \citep{zhou2026diffuplan} resolves answer markers in multi-hop search, propagates values to matching references, and revises steps selected by generated markers. In \method{}, the next executable action determines which bindings are needed, environment checks govern acceptance, and a token classifier selects the spans to repair. \keepfix{} reduces keep/delete tagging \citep{malmi2019lasertagger} and Levenshtein-style editing \citep{gu2019levenshtein} to two labels, with insertion handled by padded re-masking.

%% file: sections/conclusion.tex
\section{Conclusion}
\label{sec:conclusion}

An empty cupboard can disprove a guess without revealing where the mug is. \method{} uses the plan itself to specify what the agent still needs to find out. Across three embodied benchmarks, a single grounded attempt solves more tasks than \pp{} with up to three repairs. The same representation lets a tool-using agent defer arguments until earlier calls return. When actions themselves need to change, the diffusion planner can revise several spans together. In our comparison with an autoregressive implementation, the diffusion system uses fewer sequential planner passes and achieves a $1.5$--$2.7\times$ speedup in mean time per task, depending on the environment.

%% file: sections/limitations.tex
Our training procedure requires successful reference trajectories to identify deferred arguments and supervise repair. A dLLM capable of generating sketches and repairs in the required formats from prompts alone would eliminate the need for task-specific training and the associated reference trajectories. At runtime, binding relies on values that can be matched to observations using environment-specific checks. The representation defers argument values and assumes a specified action structure.


%% file: sections/appendix.tex
\newpage

\FloatBarrier

\section{Diffusion for \method{}}
\label{sec:planner_cost}

The order in which a plan is represented need not match
the order in which its contents become known.
In \method{}, action dependencies are specified before
execution, while concrete arguments are resolved as
evidence becomes available. Subsequent failures may
require revisiting decisions at arbitrary plan positions.
Masked diffusion naturally supports these operations
through conditional infilling of non-contiguous positions
while preserving the remaining plan. We examine whether
this capability translates into practical advantages over
autoregressive (AR) generation.

\subsection{Paradigm vs. Backbone}
\label{app:paradigm_backbone}

We train a Qwen3-8B AR planner on the same sketch,
locate, and bind examples and the same failures as
our diffusion planner, using identical executors,
grounding checks, and interaction budgets.
The AR planner generates variable assignments and
repairs failed plans through whole-plan regeneration.

On ALFWorld, switching from fully instantiated to
sketch-based planning improves AR success from
37.3\% to 81.3\% before repair and from 66.4\%
to 97.8\% after repair
(Appendix~\ref{sec:robust}), approaching the
83.6\% and 99.3\% achieved by diffusion.
This suggests that the primary success gains come
from deferring observation-dependent arguments,
rather than from the choice of backbone.
We next examine what diffusion contributes
beyond this shared planning paradigm.

\begin{table*}[!tp]
\centering
\small
\setlength{\tabcolsep}{4pt}
\resizebox{\textwidth}{!}{%
\begin{tabular}{@{}llcccccccccccc@{}}
\toprule
& & \multicolumn{3}{c}{Success (\%)}
& \multicolumn{2}{c}{Env. steps}
& \multicolumn{4}{c}{Planner forward passes}
& & & \\
\cmidrule(lr){3-5}
\cmidrule(lr){6-7}
\cmidrule(lr){8-11}
Environment & Planner
& SR$_0$ & SR$_3$ & PR
& First & All
& Sketch & Ground & Repair & Total
& Time (s) & Pass reduction & Speedup \\
\midrule
ALFWorld
& AR
& 81.3 & 97.8 & --
& 8.1 & 9.2
& 456 & 48 & 87 & 591
& 54.0 & -- & -- \\
& dLLM
& 83.6 & 99.3 & --
& 8.4 & 9.2
& 120 & 4 & 1 & 125
& 30.0 & $4.7\times$ & $1.8\times$ \\
\midrule
ScienceWorld
& AR
& 42.2 & 54.4 & 71.7
& 14.9 & 29.0
& 809 & 122 & 774 & 1,704
& 173.9 & -- & -- \\
& dLLM
& 37.8 & 44.4 & 64.0
& 12.3 & 29.7
& 206 & 28 & 19 & 253
& 116.8 & $6.7\times$ & $1.5\times$ \\
\midrule
BabyAI
& AR
& 55.4 & 57.1 & 67.7
& 11.2 & 14.9
& 294 & 134 & 196 & 623
& 58.7 & -- & -- \\
& dLLM
& 50.9 & 54.5 & 64.3
& 8.9 & 14.0
& 60 & 19 & 3 & 83
& 21.4 & $7.5\times$ & $2.7\times$ \\
\bottomrule
\end{tabular}}
\caption{Comparison of \method{} using Qwen3-8B (AR)
and DreamReasoner-8B (dLLM).
Ground includes locate and bind.
Environment steps, forward passes, and time are
per-task means. Forward passes and time are aggregated
across all rounds; time includes execution.
A forward pass denotes one planner network call:
a denoising step for dLLM or a token-generation
step for AR with KV caching.
Executor calls are excluded.
Pass reduction and speedup are relative to AR.
The dLLM results are obtained by rerunning the main
configuration with counters enabled.}
\label{tab:ar}
\label{tab:planner_cost}
\end{table*}

\subsection{Computational Advantages}
\label{app:diffusion_efficiency}

\paragraph{End-to-end efficiency.}
Table~\ref{tab:ar} shows that the diffusion
implementation requires $4.7$--$7.5\times$ fewer
sequential planner passes and achieves
$1.5$--$2.7\times$ end-to-end speedups across
the three environments, despite comparable
environment interaction counts.
On ALFWorld, both planners average 9.2 environment
steps, while diffusion reduces forward passes
for sketching from 456 to 120, grounding from
48 to 4, and repair from 87 to 1.
These counts measure sequential computation depth
rather than FLOPs, since an AR decoding pass
and a diffusion denoising pass have different costs.

\paragraph{Selective revision.}
\label{app:repair_regeneration}
To compare repair costs independently of initial
planning performance, we fix sketching, locating,
and binding on ALFWorld and give both repairers
the same 22 failed plans and histories.
Whole-plan regeneration recovers all 22 in the
first round, while \keepfix{} recovers 21
(20 in the first round).

A \keepfix{} round flags 26 of 311 plan tokens
on average and takes 1.0\,s, whereas AR
regeneration emits 362 tokens and takes 33.3\,s
on the same hardware.
The resulting plans undergo similar amounts of
textual modification (136 versus 152 inserted
and deleted tokens), partly due to step renumbering.
Selective revision thus achieves comparable
recovery at substantially lower latency.
The end-to-end improvement is smaller
(35.4\,s to 30.2\,s), as 112 of 134 tasks
require no repair.

\subsection{Limitations and Takeaway}
\label{app:diffusion_limitations}

\paragraph{Backbone-dependent semantic binding.}
On ScienceWorld, the nine-task net advantage of AR
is entirely concentrated in lifespan tasks
(24 of 27 versus 15).
Both planners produce the same sketch and reach
the same observations, but differ in their binding
choices: AR initially selects the correct animal
in 21 of 24 examined cases, compared with 13 for
diffusion.
Only 2 of the 640 binding training examples come
from lifespan tasks due to the evidence filter
(Appendix~\ref{app:envs}).
Consequently, these decisions rely largely on
the pretrained knowledge of each backbone.
The performance gap likely reflects differences
in backbone-specific knowledge of animal lifespans,
rather than an inherent limitation of diffusion-based
planning.
Since the two backbones differ in pretraining,
this comparison cannot isolate the effect of
the decoding paradigm.

\paragraph{Revision sparsity.}
The efficiency of selective revision depends on
the extent of the required edits.
On ScienceWorld, \keepfix{} flags 169 of 869
plan tokens on average and takes 32.2\,s per
round, compared with 83.8\,s for regeneration.
Rounds flagging fewer than 30 tokens take
only 0.8\,s, whereas those flagging more than
100 tokens across 60--80 spans take 43--51\,s.
The advantage of selective infilling therefore
diminishes as errors become more widespread.

\paragraph{Why diffusion?}
The benefit of \method{} in task success comes
primarily from deferring decisions until evidence
is available, a principle shared by both backbones.
Masked diffusion is particularly well suited to
this paradigm because grounding and revision
can be expressed through the same conditional
infilling operation: generating or updating
arbitrary plan positions while preserving the
remaining content.

This alignment enables parallel generation,
joint non-contiguous grounding, and selective
variable-length revision, reducing sequential
computation and practical latency.
Our results establish diffusion as an efficient
implementation of evidence-driven planning,
rather than a prerequisite for its effectiveness.
The comparison reflects the combined effects
of backbone, decoding, and repair strategy,
and does not rule out efficient AR editing
implementations.

\FloatBarrier
\section{Tasks and Evaluation Protocol}
\label{app:setup}

\subsection{Environments}
\label{app:envs}
The four environments differ in where the missing information comes from and in how the agent can acquire it. Table~\ref{tab:envs} summarizes the splits; the paragraphs below describe each environment, its source of references and what the plan variables stand for. Training and development references are screened by replay under the criteria below (Appendix~\ref{app:data}). Test references are used only for analysis.

\begin{table}[!htbp]
\centering
\small
\setlength{\tabcolsep}{3pt}
\resizebox{\columnwidth}{!}{%
\begin{tabular}{@{}lcccc@{}}
\toprule
 & Test & Train-gen / rep / dev & Expert & Steps \\
\midrule
ALFWorld & 134 & 2{,}647 / 879 / 138 & PDDL planner & 60 \\
ScienceWorld & 90 & 1{,}574 / 522 / 66 & gold path & 30 \\
BabyAI & 112 & 2{,}759 / 896 / 123 & BFS & 30 \\
BFCL & 800 & synthetic (App.~\ref{app:bfcl}) & --- & 20/turn \\
\bottomrule
\end{tabular}}
\caption{Environments and interaction caps for \method{}. Training and dev columns count verified references. The 60-step ALFWorld cap is shared across runs of a task. ScienceWorld and BabyAI have a 30-step cap per run, and BFCL has a call cap per turn.}
\label{tab:envs}
\end{table}

\paragraph{ALFWorld.}
ALFWorld \citep{shridhar2021alfworld} is a text household simulator with six task types (pick and place, clean, heat, cool, examine in light and pick two). Object instances and the receptacles that contain them are not visible until the agent goes to the receptacle and, for closed ones, opens it, so a plan written from the goal and $o_0$ must guess both. We use the 134 out-of-distribution test games and the splits of \pp{}: 2{,}665 train-gen, 888 train-rep and 140 dev games, of which 2{,}647, 879 and 138 have a verified reference. References are replays of the PDDL expert. Entity variables stand for object instances (\textit{mug 3}) and location variables for the receptacles where they are found; locate infills the next receptacle to visit.

\paragraph{ScienceWorld.}
ScienceWorld \citep{wang2022scienceworld} is a text simulator of elementary science experiments across several rooms. We use the 90 test tasks of AgentBoard \citep{ma2024agentboard}, which cover 16 task types, with AgentBoard's rewritten goals, simplifications (open doors and containers, no electrical actions) and subgoal annotations. A task succeeds when every annotated subgoal is reached. Training tasks are the remaining variations of the same 16 task types, which are disjoint from the test variations: six per type form dev (96 tasks) and the rest are split 3:1 into train-gen (1{,}936) and train-rep (637). References are replays of the simulator's gold action sequence, kept if the native score reaches 100 within 30 steps (1{,}574, 522 and 66 verified). In sketch targets, entity arguments whose names are absent from the goal and initial observation become variables. A separate filter retains a Bind example only when the target entity is supported by the available replay prefix, which includes the initial observation (Section~\ref{sec:training}). The variable remains in the sketch target even if the filter discards its Bind example. Navigation (\texttt{go to}, \texttt{look around}) is collapsed into an \texttt{explore} step, during which locate repeatedly infills the next navigation command until the needed object is in view.

\paragraph{ScienceWorld gold replay on the test set.}
Of the 90 native gold trajectories, 83 reach a native simulator score of 100. AgentBoard credits 51 as successful without a step cap and 43 within 30 steps. Its success criterion requires matching all annotated subgoals. Among the 39 uncapped replays that fail this criterion, 18 differ from the annotation in the object selected, 11 lack an opening observation because the container starts open in the AgentBoard configuration, seven differ in container choice or pouring order, and three have other observation mismatches (two lifespan tasks and one thermometer task). These counts describe the replay of the native gold trajectories. An agent can take a different route and satisfy the annotated subgoals.

\paragraph{BabyAI.}
BabyAI \citep{chevalier2019babyai} is a partially observed grid world. We use AgentBoard's text version, which describes the objects in the agent's egocentric view and offers high-level actions (\texttt{go to}, \texttt{pickup}, \texttt{toggle}, \texttt{go through} a door) that are compiled to primitive moves. The test set is AgentBoard's 112 tasks (28 levels, four seeds each) with its progress annotations. Training tasks use the same levels with disjoint seeds: 110 per level for train-gen, 36 for train-rep and 5 for dev (3{,}080, 1{,}008 and 140 tasks). References come from a breadth-first search over the high-level actions on full copies of the simulator state, which is privileged, and 2{,}759, 896 and 123 are verified. For hindsight labeling, only the initial observation provides known values. Entity candidates are action arguments with instance numbers (e.g., \texttt{red ball 1}). We strip the instance number and substring-match the name against the initial observation, so a visible object of the same colour and type makes that name known. Turning and moving forward are collapsed into an \texttt{explore} step represented by a location variable.

\paragraph{BFCL.}
In BFCL multi-turn function calling \citep{patil2025bfcl}, the agent serves a multi-turn user conversation by calling simulated APIs (file system, messaging, social posting, ticketing, trading, travel booking and vehicle control). The unknown values are identifiers and other arguments returned by earlier calls in the same turn, which become entity variables. We use all 800 entries of the four multi-turn categories (base, missing function, missing parameter and long context) from the \texttt{BFCL\_v4\_multi\_turn\_*} splits shipped with \texttt{bfcl\_eval} 2026.3.23, using that release's multi-turn checker. We also report results on the 200 BFCL~v3 multi-turn entries sampled by \citet{lu2026bitter}, using the v3 release (\texttt{bfcl-eval} 2025.6.8) and its API classes. BFCL has no training split, so we train on synthetic conversations over its simulated APIs after filtering for overlap with the test entries, and we never roll back the API state during evaluation (\S\ref{sec:bfcl}, Appendix~\ref{app:bfcl}).

\subsection{Environment-Specific Grounding}
\label{app:grounding_protocol}

The embodied tasks use entity and location variables. For an invalid or repeated search proposal, the controller falls back to an unvisited admissible location. The grounding predicate $C(z_k,v,H_t,\mathcal{B}_t)$ compares names as whole phrases, ignoring case. The search action, the variables grouped in a bind call, and the evidence required for acceptance depend on the environment.

\paragraph{ALFWorld.}
Locate infills the receptacle in a \texttt{goto} step. Bind jointly proposes an entity instance and its receptacle. The entity must belong to the required object class, have appeared in an observation of the current run, and be unused by other variables. When the proposal fails, the controller uses the most recently observed admissible instance. The controller sets the receptacle to where the accepted instance was last seen.

\paragraph{ScienceWorld and BabyAI.}
Locate infills the next navigation command in an \texttt{explore} step. Bind proposes the entity value, and the controller records the executed route that revealed the accepted instance. ScienceWorld requires a non-generic entity name from the latest observation and expands the value to the full name as listed there. BabyAI requires that the entity occur in the latest observation and match the goal's colour constraints and any direction specified relative to the start. A rejected proposal leads to further evidence acquisition within the interaction budget.

\paragraph{BFCL.}
The grounding check applies to deferred plan variables. A proposed binding must identify a concrete value that occurs in the conversation so far or in an observed call result from the current turn. The controller excludes function documentation from this check and continues to gather evidence when it rejects a proposal. The planner can use documented values, such as allowed enum options, directly as static arguments (Appendix~\ref{app:bfcl}).

\subsection{Metrics and Compared Systems}

\paragraph{Metrics.}
We report the success rate (SR) after each repair round, up to three, and the AgentBoard progress rate (PR), the fraction of annotated subgoals reached by the final run \citep{ma2024agentboard}. For ALFWorld it is computed offline from the saved trajectories. We also report the end-to-end wall-clock time and the number of environment steps per task, both summed over all runs, and success under step and time budgets. For BFCL we report the official accuracy per category and the unweighted mean. Outside ALFWorld, the two \method{} rows come from separate runs.

\paragraph{Compared systems.}
The plan-based systems share the DreamReasoner-8B planner backbone and Qwen3-8B executor \citep{yang2025qwen3}. Repair-enabled planners use at most three rounds and the full execution history in the repair context. Embodied retries start from the initial state. We evaluate \method{} without \keepfix{} on BFCL. \pp{} is our reproduction of the method of \citet{kumar2026planandpatch}: a guessing planner trained jointly for generation and repair, with Qwen3-8B selecting the steps to re-infill. As in the original design, one jointly trained checkpoint serves both generation and repair. We train it as a LoRA adapter (Table~\ref{tab:hparams}) on the same backbone and the same replay-verified references as \method{}, and the ScienceWorld, BabyAI and BFCL versions are our own adaptations with the same recipe, so absolute scores can differ from the published ones. \pp{} + \keepfix{} keeps the guessing planner but replaces region selection and repair with self-diagnosed token editing, with its own trained adapters. \method{} is evaluated without repair, with the off-policy \keepfix{} repairer trained on the guessing planner's failures, and with the on-policy repairer, which is the full method.

\pp{} and its variants receive 60 steps per run on ALFWorld. On that benchmark, \method{} shares a single 60-step allotment across all runs of a task. On ScienceWorld and BabyAI, all plan-based systems receive a fresh 30-step allotment for each run, including retries. Search actions count toward the same cap as execution actions (Table~\ref{tab:envs}).

ReAct \citep{yao2023react} and Reflexion \citep{shinn2023reflexion} use no planner and no training data. We run the agents of \citet{lu2026bitter} with Qwen3-8B, the model that serves as executor in the other systems: their instruction and in-context examples for each environment, their decoding (temperature 0.1, at most 128 new tokens per step), the list of available commands appended to every observation, and their mapping of the output to an environment command. At each step the agent sees the last ten actions and observations of the trial. Each trial has the per-run step budget of the guessing planners (60 steps on ALFWorld, 30 on ScienceWorld and BabyAI), and success and progress are measured as for the other systems. After a failed trial the model writes a reflection on its trajectory, the environment is reset, and the next trial sees all reflections so far, for at most three further trials; the first trial alone is the ReAct result.
Unlike \citet{lu2026bitter}, we load the model in-process with its thinking mode disabled.

\FloatBarrier

\section{Why Initial Plans Fail}
\label{app:taxonomy}

\subsection{Failure Annotation and Agreement}

\paragraph{Case selection.}
The pilot includes every first-attempt failure with a generated plan: 85 in ALFWorld, 63 in ScienceWorld and 72 in BabyAI. Three of the 75 failed BabyAI pilot attempts stopped on environment errors before generating plans (\texttt{L29\_s1234}, \texttt{L24\_s1237}, \texttt{L7\_s1236}); those tasks ran normally in the main evaluation. Among the included cases, reference replay failed for 14 of 63 ScienceWorld cases and 7 of 72 BabyAI cases. The annotation protocol treats these references as hints.

\paragraph{Protocol.}
Each of the 220 failed initial plans of Section~\ref{sec:pilot} was summarized as a case card with the goal, $o_0$, the generated plan, the executed actions with their observations, and the reference trajectory with its replay observations; cards contain no repair outcome. Every card received exactly one root-cause label from a written protocol: (A) a wrong argument value although $g$ and $o_0$ determine a valid one; (B) a wrong argument value that $g$ and $o_0$ cannot determine, with a valid value observed during the failed execution; (C) as B, but with no valid value observed; (D) wrong, missing, extra or misordered actions or dependencies that fail even with correct values; (E) several independent causes, an executor deviation from a valid plan, or no identifiable cause. The protocol states that a difference from the reference is not by itself an error (any instance of the required type is valid), that downstream consequences of one error count once, that names are matched as whole phrases (\textit{butterknife~1} is not \textit{knife~1}), that navigation missing only because a target's location was unknown is an argument error, and that a failure with several argument errors takes the least supported category. In BabyAI, observations are egocentric and an object can be targeted only when in view; in ScienceWorld, native gold references can miss AgentBoard subgoals on replay and serve as hints (Appendix~\ref{app:envs}). The labels were proposed by LLM agents following this protocol in batches of 18--22 cards, and an author then checked every label against its case card. To measure their reliability, a second annotation pass labelled all 220 cards again with the same written protocol, by separate agents that had no access to the first labels (Table~\ref{tab:agreement}). The two passes agree on 87.3\% of the failures (Cohen's $\kappa{=}0.77$), and on 93.6\% ($\kappa{=}0.83$) for the distinction the findings of Section~\ref{sec:pilot} rest on, evidence errors (B or C) against all other categories. Agreement is highest in ALFWorld, where almost every failure concerns an object's location, and lowest in ScienceWorld, where most disagreements are between A and E: whether focusing on the wrong substance is a value that $g$ determines or one of several causes. Under the second pass, B and C account for 75.9\% of the failures (72.3\% under the first) and C for 88.6\% of these (86.2\%), so the conclusions do not depend on the pass. The agreement scores compare the two independent LLM annotation passes. Human involvement was limited to the case-by-case review of the proposed labels described above. A rule-based labelling that aligns plan and reference step by step agrees with these labels on only 62\%, 52\% and 25\% of the failures in ALFWorld, ScienceWorld and BabyAI, mostly because it counts navigation towards an unknown location as a structural error.

\begin{table}[!htbp]
\centering
\small
\setlength{\tabcolsep}{4pt}
\begin{tabular}{@{}lrrrrr@{}}
\toprule
& $N$ & Agree & $\kappa$ & Agree$_{\text{B+C}}$ & $\kappa_{\text{B+C}}$ \\
\midrule
ALFWorld & 85 & 98.8 & 0.97 & 100.0 & 1.00 \\
ScienceWorld & 63 & 77.8 & 0.66 & 90.5 & 0.81 \\
BabyAI & 72 & 81.9 & 0.68 & 88.9 & 0.75 \\
\midrule
All & 220 & 87.3 & 0.77 & 93.6 & 0.83 \\
\bottomrule
\end{tabular}
\caption{Agreement between two independent LLM annotation passes of the failure categories (\%, Cohen's $\kappa$), over all five categories and for evidence errors (B or C) against the rest.}
\label{tab:agreement}
\end{table}

\FloatBarrier
\subsection{One-Round Recovery by Failure Type}

Table~\ref{tab:taxonomy} gives every category with the one-round recovery of the three repair strategies of Section~\ref{sec:pilot}, averaged over three executor seeds.

\begin{table}[!htbp]
\centering
\small
\setlength{\tabcolsep}{3pt}
\resizebox{\columnwidth}{!}{%
\begin{tabular}{@{}lrrrrr@{}}
\toprule
Category & $N$ & Share & Detector & Ref.-aligned & Regenerate \\
\midrule
\multicolumn{6}{@{}l}{\textit{ALFWorld (85 failures)}}\\
A initially available & 0 & 0.0 & -- & -- & -- \\
B later acquired & 14 & 16.5 & 45.2 & 21.4 & 14.3 \\
C still missing & 65 & 76.5 & 40.0 & 27.7 & 10.8 \\
D structural & 4 & 4.7 & 100.0 & 75.0 & 0.0 \\
E mixed / other & 2 & 2.4 & 33.3 & 33.3 & 0.0 \\
\midrule
\multicolumn{6}{@{}l}{\textit{ScienceWorld (63 failures)}}\\
A initially available & 11 & 17.5 & 18.2 & 0.0 & 18.2 \\
B later acquired & 2 & 3.2 & 0.0 & 0.0 & 0.0 \\
C still missing & 32 & 50.8 & 0.0 & 0.0 & 0.0 \\
D structural & 9 & 14.3 & 0.0 & 0.0 & 0.0 \\
E mixed / other & 9 & 14.3 & 0.0 & 0.0 & 0.0 \\
\midrule
\multicolumn{6}{@{}l}{\textit{BabyAI (72 failures)}}\\
A initially available & 2 & 2.8 & 0.0 & 0.0 & 0.0 \\
B later acquired & 6 & 8.3 & 16.7 & 33.3 & 0.0 \\
C still missing & 40 & 55.6 & 5.0 & 7.5 & 7.5 \\
D structural & 6 & 8.3 & 0.0 & 0.0 & 16.7 \\
E mixed / other & 18 & 25.0 & 0.0 & 0.0 & 0.0 \\
\bottomrule
\end{tabular}}
\caption{Failure categories of the \pp{} planner and their one-round recovery (\%) by repair strategy (detector: Qwen3-8B region selection; ref.-aligned: the region aligned with the reference trajectory; regenerate: the whole plan re-infilled).}
\label{tab:taxonomy}
\end{table}

\paragraph{Action-level view.}
In ALFWorld, the guessing planner's initial plans contain 151 \texttt{take} steps across the 134 test games. Only 41 (27.2\%) name an object--receptacle association that the reference confirms, 29 (19.2\%) are confirmed wrong, and 81 (53.6\%) refer to receptacles the reference never visits and are therefore unverifiable from the replay.

\FloatBarrier
\subsection{Evidence Interventions}
\label{app:evidence}

For the interventions of Section~\ref{sec:pilot}, a failure is \emph{evidence-complete} if every value that the reference first observes after $o_0$ occurs in the observations of the failed run, and \emph{evidence-missing} otherwise; failures whose reference has no such value are excluded. This grouping is defined automatically and differs from the categories of Appendix~\ref{app:taxonomy}. \emph{Inject} adds to the repair context of evidence-missing failures the reference route (actions and observations) up to the observation that reveals each missing value; it therefore provides reference-derived guidance as well as evidence. \emph{Remove} deletes from evidence-complete failures every observation that reveals a value. Table~\ref{tab:pilot} reports all three repair strategies.

\begin{table}[!htbp]
\centering
\small
\setlength{\tabcolsep}{3pt}
\resizebox{\columnwidth}{!}{%
\begin{tabular}{@{}l cc cc@{}}
\toprule
& \multicolumn{2}{c}{Evidence complete} & \multicolumn{2}{c}{Evidence missing} \\
\cmidrule(lr){2-3}\cmidrule(lr){4-5}
Region & actual & removed & actual & injected \\
\midrule
\multicolumn{5}{@{}l}{\textit{ALFWorld (21 / 64 failures)}}\\
Qwen3-8B detector & 63.5 & 19.0 & 37.0 & 71.4 \\
Reference-aligned & 42.9 & 23.8 & 24.5 & 59.4 \\
Regenerate plan   & 14.3 & 4.8  & 9.4  & 29.7 \\
\midrule
\multicolumn{5}{@{}l}{\textit{ScienceWorld (6 / 43 failures)}}\\
Qwen3-8B detector & 16.7 & 16.7 & 0.0 & 16.3 \\
Reference-aligned & 0.0  & 0.0  & 0.0 & 16.3 \\
Regenerate plan   & 16.7 & 16.7 & 0.0 & 9.3 \\
\midrule
\multicolumn{5}{@{}l}{\textit{BabyAI (9 / 59 failures)}}\\
Qwen3-8B detector & 11.1 & 0.0 & 3.4 & 3.4 \\
Reference-aligned & 11.1 & 0.0 & 6.8 & 8.5 \\
Regenerate plan   & 11.1 & 0.0 & 5.1 & 1.7 \\
\bottomrule
\end{tabular}}
\caption{One-round repair success (\%) with the evidence of the failed run as observed (actual), with the revealing observations removed, or with reference-derived evidence injected; same failed plans in every column of a group, three executor seeds.}
\label{tab:pilot}
\end{table}


\section{Repairing Fully Instantiated Plans}
\label{app:support}

This appendix examines repair for planners that guess, which motivates the design of \keepfix{} and the repair context used throughout. Unless stated otherwise, it uses one repair round and a recent-history repair context (the last 20 action--observation pairs of the latest run). Two planners appear: the guessing planner of \pp{}, trained jointly for generation, region repair and subgoal-level diagnosis, and the guessing planner of \pp{} + \keepfix{}, which is additionally trained with the \keepfix{} objectives; the pilot planner of \S\ref{sec:pilot} is an earlier planner trained with the same recipe.

\FloatBarrier
\subsection{Where to Repair}
\label{app:region}

Table~\ref{tab:region} compares ways of choosing what to repair; the feedback template is the same for every selector, and the numbers are lower than in Table~\ref{tab:main} because only one round and a shorter context are used. Likelihood-drop localization scores each step by how much the execution evidence lowers the planner's likelihood of it; it needs no judge but is slow and the weakest selector. Subgoal tags, a one-forward-pass diagnosis that marks whole subgoals, is fast but coarse. \keepfix{} recovers the most failures (40.0\% of the initial failures), and its final success matches the Qwen3 detector on the first planner (59.7\% against 60.4\%), while diagnosing in 0.17\,s instead of 3.1\,s and repairing in 0.8\,s instead of 2.2\,s. Region repair is weaker on the second planner than on the first, so the gap of 8.2 points between \keepfix{} and the Qwen3 detector within that planner is not evidence of an overall gain; we claim parity in accuracy at a much lower cost, not superiority.

\begin{table}[!htbp]
\centering
\small
\setlength{\tabcolsep}{4pt}
\begin{tabular}{@{}lcccc@{}}
\toprule
Selector & Final & Rec. & Detect & Repair \\
\midrule
\multicolumn{5}{@{}l}{\textit{Planner of \pp{} (3 seeds)}}\\
Qwen3 detector & 60.4 & 37.6 & 3.25\,s & -- \\
Subgoal tags & 58.5 & 34.5 & 0.23\,s & -- \\
Likelihood drop & 51.0 & 22.7 & 9.26\,s & -- \\
\midrule
\multicolumn{5}{@{}l}{\textit{Planner of \pp{} + \keepfix{} (3 seed)}}\\
Qwen3 detector & 51.5 & 27.8 & 3.12\,s & 2.2\,s \\
Subgoal tags & 57.5 & 36.7 & 0.24\,s & -- \\
\keepfix{} & 59.7 & \textbf{40.0} & \textbf{0.17\,s} & \textbf{0.8\,s} \\
\bottomrule
\end{tabular}
\caption{Choice of the repair region on ALFWorld (134 test games, one repair round, recent-history context). Final: success (\%); Rec.: share of initially failed tasks recovered (\%). Initial success is 36.6\% for the first planner and 32.8\% for the second.}
\label{tab:region}
\end{table}

\subsection{What the Repair Context Needs}
\label{app:history}

The repair context must show the repairer what went wrong. We repaired the pilot planner with and without the execution evidence block in the repair canvas (Table~\ref{tab:evidence}). Evidence helps every selector and matters most for the Qwen3 detector, whose region choice alone tells the repairer little. Even with evidence, the reference-aligned region repairs fewer failures than the Qwen3 detector, in line with the pilot study: knowing \emph{where} the error is does not tell the repairer \emph{what} the right value is. How much history to include also matters. Giving the repairer the full history of all runs instead of the last 20 action--observation pairs of the latest run raises success after one round from 61.2\% to 64.9\% with the Qwen3 detector and from 59.0\% to 65.7\% with subgoal tags (planner of \pp{}, seed 1). All repair-enabled planning systems in the main experiments use the full repair history.

\begin{table}[!htbp]
\centering
\small
\resizebox{\columnwidth}{!}{%
\begin{tabular}{@{}lcccc@{}}
\toprule
& \multicolumn{2}{c}{Repair success} & \multicolumn{2}{c}{Final SR} \\
\cmidrule(lr){2-3}\cmidrule(lr){4-5}
Selector & w/o ev. & with ev. & w/o ev. & with ev. \\
\midrule
Qwen3 detector     & 4.4  & 24.9 & 35.1 & 49.0 \\
Likelihood drop (step)& 13.2 & 19.8 & 41.0 & 45.5 \\
Likelihood drop (set)& 16.8 & 24.2 & 43.5 & 48.5 \\
Oracle region      & 14.3 & 18.7 & 41.8 & 44.8 \\
\bottomrule
\end{tabular}}
\caption{Effect of execution evidence in the repair canvas (\%, one round, 3 seeds, initial success 32.1\%).}
\label{tab:evidence}
\end{table}

\FloatBarrier
\subsection{Repeated Repair Rounds}
\label{app:rounds}

Table~\ref{tab:rounds} runs up to three repair rounds on the pilot planner. Most of the gain comes in the first two rounds, and the third adds at most 1.5 points (3.7 for single-step likelihood drop). A guessing planner thus pays for several expensive rounds with diminishing returns, whereas \method{} solves 83.6\% of the games before its first repair.

\begin{table}[!htbp]
\centering
\small
\begin{tabular}{@{}lcccc@{}}
\toprule
Selector & R0 & R1 & R2 & R3 \\
\midrule
Qwen3 detector    & 32.1 & 49.0 & 59.7 & 60.4 \\
Likelihood drop (step)& 32.1 & 45.5 & 53.0 & 56.7 \\
Likelihood drop (set)& 32.1 & 48.5 & 58.2 & 59.0 \\
Oracle region     & 32.1 & 44.8 & 52.2 & 53.7 \\
\bottomrule
\end{tabular}
\caption{Cumulative success (\%) over repair rounds on the pilot planner (3 seeds, recent-history repair context).}
\label{tab:rounds}
\end{table}


\section{Sketch Generation, Execution, and Repair}
\label{app:pseudocode}

This appendix states the three procedures of \S\ref{sec:method} as pseudocode: Algorithm~\ref{alg:hindsight} derives the training targets of the sketch planner, Algorithm~\ref{alg:plansketch} runs the embodied agent, and Algorithm~\ref{alg:keepfix} performs one \keepfix{} repair.

\paragraph{Algorithm~\ref{alg:hindsight}.} The algorithm illustrates the ALFWorld sketch construction rule. Eligible entity mentions share one placeholder, and the expert route collapses into one locate step. Appendix~\ref{app:envs} describes the rules for ScienceWorld and BabyAI.

\begin{algorithm}[H]
\caption{Hindsight plan variables in ALFWorld}
\label{alg:hindsight}
\small
\begin{algorithmic}[1]
\Require verified plan $\pi^\star$, replay observations $o_1,\ldots,o_T$, known values $K_0$ (\S\ref{sec:hindsight})
\State $k \gets 0$; $\tilde\pi \gets \pi^\star$
\For{each step $i$ of $\pi^\star$ that acquires an entity $e$ at location $\ell$}
  \If{$e \notin K_0$ \textbf{and} $e$ occurs in some $o_j$, $j<i$}
    \State $k \gets k+1$
    \State replace $e$ by an entity variable $z_e$ in step $i$ and in every later step of $\tilde\pi$
    \State replace $\ell$ by a location variable $z_\ell$ in step $i$
    \State collapse the navigation steps to $\ell$ before step $i$ into one acquisition step \texttt{goto} $z_\ell$
  \EndIf
\EndFor
\State \Return $\tilde\pi$ \Comment{target for plan generation}
\end{algorithmic}
\end{algorithm}

\paragraph{Algorithm~\ref{alg:plansketch}.} The embodied agent resolves variables using the environment-specific checks and fallbacks in Appendix~\ref{app:grounding_protocol}. Search and execution draw from the same step allotment. ALFWorld carries the remaining steps across runs, while ScienceWorld and BabyAI reset the allotment at the start of each run. Repair uses the accumulated history, while binding uses the observations eligible under the environment's grounding predicate.

\begin{algorithm}[H]
\caption{\method{} agent for embodied environments}
\label{alg:plansketch}
\small
\begin{algorithmic}[1]
\Require goal $g$, initial observation $o_0$, planner adapters, executor, step budget $B$ and its scope, repair limit $R$
\State $\pi \gets \textsc{Generate}(g,o_0)$; $E \gets [\,]$ \Comment{accumulated repair history}
\State $b \gets B$ \Comment{remaining steps}
\For{$r=0,\ldots,R$}
  \If{budget applies per run} \State $b \gets B$ \EndIf
  \State start the run from $o_0$; track current observations and plan bindings
  \For{each step $x$ of $\pi$ in order}
    \If{$b=0$} \textbf{break} \EndIf
    \State resolve unbound arguments of $x$ by locating and binding with eligible observations and at most $b$ search actions
    \State deduct search actions from $b$ and append their observations to $E$
    \State propagate accepted bindings to all occurrences in $\pi$
    \If{$x$ still contains an unbound argument} \Return failure \EndIf
    \If{$b=0$} \textbf{break} \EndIf
    \State execute the grounded step; deduct one step from $b$ and record the action and observation in $E$
    \If{goal reached} \Return success \EndIf
    \If{step failed} \textbf{break} \EndIf
  \EndFor
  \If{any variable remains unbound} \Return failure \EndIf
  \If{$r<R$ and ($b>0$ or the budget applies per run)}
    \State $\pi \gets \keepfix{}(\pi,E)$
  \EndIf
\EndFor
\State \Return failure
\end{algorithmic}
\end{algorithm}

\paragraph{Algorithm~\ref{alg:keepfix}.} One forward pass tags every plan token (line~1); the cap $\beta$ prevents a full rewrite (line~2). Spans get extra masks for insertions (line~4), are infilled jointly so edits in different subgoals stay consistent (line~5), and end at their first \texttt{[delete]}, which turns substitution, deletion and insertion into one operation (line~6).

\begin{algorithm}[H]
\caption{\keepfix{}: one self-diagnosed repair}
\label{alg:keepfix}
\small
\begin{algorithmic}[1]
\Require failed plan tokens $x_{1..n}$; evidence $E$; $\tau, \beta, m, s$
\State $p_{1..n} \gets$ $P(\textit{fix})$ at each plan position \Comment{one forward pass, diagnosis adapter}
\State $F \gets \{t : p_t > \tau\}$, keeping only the $\lfloor\beta n\rfloor$ highest-scoring
\State merge runs of $F$ separated by $\le m$ kept tokens into spans $[a_j,b_j)$
\State replace each span by $\max(8, \mathrm{round}(1.5(b_j-a_j))+s)$ masks
\State infill all spans jointly \Comment{span adapter}
\State cut each span at its first \texttt{[delete]} token
\State \Return repaired plan
\end{algorithmic}
\end{algorithm}


\section{Training and Implementation}

\subsection{Data Construction}
\label{app:data}

\paragraph{Reference plans.}
For ALFWorld we replay the PDDL expert trajectory of every training game. Each executed action, its arguments and its observation form one leaf step, and a rule groups consecutive steps into subgoals of the form ``navigate, then manipulate''. A plan is kept only if its replay succeeds. Expected observations are state predicates determined by the step's action and arguments (\textit{agent is holding soapbottle 3}, \textit{soapbottle 3 is in drawer 4}, \textit{drawer 4 is open}), not the raw observation, which is kept separately for execution evidence and for the hindsight rule. Intents summarise a subgoal using object types only (\textit{Open the drawer and put the soapbottle in the drawer}). Thoughts are written from a template. The experts of the other environments are described in Appendix~\ref{app:envs}; their references are converted into the same plan format, with navigation grouped into subgoals in the same way.

\paragraph{No leakage from test tasks or privileged information.}
The expert's privileged knowledge enters training only through training targets, and only for training tasks. Hindsight variables and the locate and bind targets are derived from replays of train-gen and train-rep references. At test time the planner sees only the goal, $o_0$ and its own execution evidence; locate proposes places from that evidence, and bind accepts a value only if it occurs in the evidence, so no value can come from a reference. \keepfix{} labels are alignments with verified plans of the \emph{same training task}, on-policy failures are collected on train-gen and train-rep only, and $\tau$ and $m$ are calibrated on dev, which is disjoint from test. At test time the tagger and the span repairer see only the failed plan, the goal, $o_0$ and the execution history, with reference-assisted inputs reserved for the pilot analyses. No test task is used for training, model selection or calibration; expert replays of test games serve only the analyses (the pilot study and reference-aligned region selection and evidence injection). In the other environments, ScienceWorld and BabyAI training tasks are disjoint from the AgentBoard test sets, and BFCL's synthetic training conversations are filtered for overlap with the test entries, with repair triggered only by error results (Appendix~\ref{app:bfcl}).

\paragraph{Splits and counts.}
Table~\ref{tab:datacounts} lists the ALFWorld data. The guessing planner of \pp{} is trained in three stages: (1) a generation-only planner on train-gen, (2) running it on train-rep to collect real failures, and (3) joint training of generation and repair from the base model. The sketch planner is trained on the hindsight versions of the same references. Its locate and bind examples are extracted from the replays: every navigation step of a locate phase gives one locate example (the evidence so far as input, the expert's next receptacle as target) and every variable gives one bind example. The on-policy repairer is trained on failures of the \method{} agent, collected by running it on train-gen and train-rep.

\begin{table}[!htbp]
\centering
\small
\setlength{\tabcolsep}{4pt}
\resizebox{\columnwidth}{!}{%
\begin{tabular}{@{}lr@{}}
\toprule
Tasks: train-gen / train-rep / dev / test & 2{,}665 / 888 / 140 / 134 \\
Verified references: train-gen / train-rep / dev & 2{,}647 / 879 / 138 \\
\midrule
\multicolumn{2}{@{}l}{\textit{Guessing planner}}\\
Real runs on train-rep (failed) & 879 (525) \\
Synthetic perturbations, train-rep / dev & 879 / 138 \\
Repair examples (real + synthetic) & 1{,}404 \\
Joint training examples: gen / region repair / diagnosis / span & 2{,}647 / 1{,}404 / 2{,}165 / 2{,}165 \\
\midrule
\multicolumn{2}{@{}l}{\textit{Sketch planner}}\\
Training examples: gen / locate / bind & 2{,}647 / 8{,}947 / 4{,}199 \\
Dev examples: gen / locate / bind & 138 / 301 / 157 \\
Agent runs on train-gen + train-rep (failed, unbound) & 3{,}526 (443, 25) \\
Agent runs on dev (failed) & 138 (16) \\
On-policy repair examples: diagnosis / span & 3{,}107 / 3{,}105 \\
\bottomrule
\end{tabular}}
\caption{ALFWorld data. Failed plans are labelled by exact alignment with the nearest verified plan; each failure can yield several examples (copies with different verified targets and full-history contexts).}
\label{tab:datacounts}
\end{table}

\paragraph{Synthetic perturbations.}
Each synthetic failure injects one, two or three errors into a verified plan (with probability 0.5, 0.3, 0.2): replacing an object or a receptacle, deleting a precondition step, or swapping adjacent steps. Replacing an object also rewrites the downstream steps that depend on it, creating causal chains. The perturbed plan is executed in the environment to obtain real evidence, and its labels are obtained by alignment with the original plan.

\paragraph{\keepfix{} labels.}
The edit between a failed plan and each candidate verified plan is the exact minimum token edit with unit costs for substitution, deletion and insertion; the candidate with the smallest edit is the target. On the guessing planner's train-rep failures, the median edit is 20 tokens, 49\% of the failures need edits in more than one subgoal (61.5\% of the real failures) and 58\% include an insertion. The padding $s$ is the 95th percentile of the net inserted length (51 tokens, rounded up to 56) and the budget $\beta$ the 99th percentile of the \textsc{fix} fraction (0.33).

\FloatBarrier
\subsection{Adapter Training and Checkpoint Selection}
\label{app:training}

\paragraph{Role-specific adapters.}
In embodied tasks, all five planning roles (sketch generation, locate, bind, diagnosis and span revision) share one dLLM backbone with a LoRA adapter for each role \citep{hu2022lora}. At inference time, we load the adapter for the active role. Appendix~\ref{app:bfcl} describes the BFCL checkpoint selection. Generation, locate, bind and span revision are trained through infilling, while diagnosis uses token-level \textsc{keep}/\textsc{fix} classification.

\paragraph{Nearest reference and alignment.}
For a failed training plan $\pi^{-}$, the revision target is its nearest replay-verified successful reference,
\begin{equation}
    \pi^\star_{\mathrm{near}} = \arg\min_{\pi^\star\in\mathcal{R}} d_{\mathrm{edit}}(\pi^{-},\pi^\star),
\end{equation}
where $\mathcal{R}$ is the set of verified references for the same task and $d_{\mathrm{edit}}$ is the exact minimum token edit distance with unit costs for substitution, deletion and insertion. The optimal alignment labels substituted and deleted tokens \textsc{fix} and unchanged tokens \textsc{keep}. A pure insertion labels the token immediately following the insertion point, whose span target is the inserted content followed by the original token. In the example of Figure~\ref{fig:overview}c, the missing steps \texttt{goto desk 1} and \texttt{use desklamp 1} are inserted before the subgoal end, so the first token of \texttt{[SG\_END]} is labeled \textsc{fix} and its span target is the two steps followed by that token. The statistics of the resulting edits and the choice of $s$ and $\beta$ are given in Appendix~\ref{app:data}.

\paragraph{Objectives.}
The diagnosis adapter is trained with token-level cross-entropy over the label words \texttt{keep} and \texttt{fix} at every plan position, with weight 5 on \textsc{fix} labels. The span adapter is trained to infill the reference content of each padded span, followed by \texttt{[delete]} tokens up to the span length. Sketch generation, locate and bind are trained with the masked-infilling objective of the planner. For the off-policy repairer, real failures are complemented by synthetic perturbations of verified plans (Appendix~\ref{app:data}); the on-policy repairer uses failures of the sketching agent on train-gen and train-rep.

\paragraph{Schedule and checkpoint selection.}
Generation and infilling follow the block-size curricula of \pp{} (Table~\ref{tab:hparams}). The objectives reach their development optimum at very different points (Appendix~\ref{app:design}), so every adapter is selected by its own development objective rather than taken from one shared checkpoint. All other hyperparameters are listed in Appendix~\ref{app:impl}.

\subsection{Implementation Details}
\label{app:impl}

\paragraph{Models.}
The planner is DreamReasoner-8B \citep{dreamreasoner}, a block-diffusion language model. The executor and the baseline failure detector are Qwen3-8B \citep{yang2025qwen3}, used without fine-tuning and with thinking disabled. DreamReasoner-8B falls back to causal attention when no attention mask is passed, so we always pass one explicitly: a block-causal mask on the absolute block grid for plan generation, and a full bidirectional mask for every infilling and tagging canvas (locate, bind, diagnosis and span repair), in training and at inference alike.
Training and evaluation use 8 $\times$ AMD Instinct MI250 GPUs.

\paragraph{Hyperparameters.} Table~\ref{tab:hparams} gives the ALFWorld configuration. Table~\ref{tab:envhparams} lists the settings that vary across environments.

\begin{table}[!htbp]
\centering
\small
\setlength{\tabcolsep}{4pt}
\resizebox{\columnwidth}{!}{%
\begin{tabular}{@{}ll@{}}
\toprule
\multicolumn{2}{@{}l}{\textit{Supervised fine-tuning (all planners and roles)}}\\
LoRA rank / $\alpha$ / dropout & 64 / 128 / 0.05 \\
LoRA target modules & q, k, v, o, gate, up, down projections \\
Optimizer & AdamW, lr $10^{-4}$, no weight decay, clip 1.0 \\
Effective batch size & 16 sequences \\
Warm-up & 0.5 epoch, then reduce-on-plateau ($\times0.5$, $\le3$ times) \\
Dev evaluation & twice per epoch, patience 3, min.\ improvement 0.002 \\
Checkpoint selection & best dev loss per objective (one adapter per role) \\
Max.\ sequence length & 4096 tokens \\
Precision & bf16 frozen base, fp32 adapters, data parallel \\
\textsc{fix} label weight in the tagging loss & 5 \\
Generation block sizes (weights) & 4--1024 (24, 20, 16, 12, 8, 6, 5, 4, 3) \\
Repair block sizes (weights) & 32--4096 (2, 3, 4, 6, 10, 24) \\
Seed & 42 \\
\midrule
\multicolumn{2}{@{}l}{\textit{Inference}}\\
Plan generation & greedy, block size 4, 256 steps, max.\ 1024 tokens \\
Infilling (locate, bind, span) & greedy confidence-based unmasking: \\
& threshold 0.95, $\eta_{\min}{=}0.7$, $\kappa{=}0.7$, radius 4 \\
Mask positions per variable occurrence & 8 \\
Locate/bind evidence & last 30 action--observation pairs, \\
& 400 characters per observation \\
Repair evidence & full history of all runs (verbatim) \\
\keepfix{} $\tau$ / $m$ (off-policy) & 0.7 / 16 \\
\keepfix{} $\tau$ / $m$ (on-policy) & 0.5 / 2 \\
\keepfix{} padding $s$ / budget $\beta$ & 56 tokens / 0.33 \\
Repair rounds / step budget & 3 / 60 environment steps$^\ast$ \\
Executor decoding & temperature 0.6, top-$p$ 0.95, max.\ 32 tokens \\
\bottomrule
\end{tabular}}
\caption{Hyperparameters for ALFWorld. Other environments use the same values except those in Table~\ref{tab:envhparams}. $^\ast$Shared by all runs of a task for \method{}; per run for the guessing planners, as in \pp{}.}
\label{tab:hparams}
\end{table}

\begin{table}[!htbp]
\centering
\small
\setlength{\tabcolsep}{3pt}
\resizebox{\columnwidth}{!}{%
\begin{tabular}{@{}lcccc@{}}
\toprule
& ALFW & SciW & BabyAI & BFCL \\
\midrule
Test tasks & 134 & 90 & 112 & 800 \\
Step budget & 60 & 30 & 30 & 20 calls/turn \\
Max.\ plan length (tokens) & 1024 & 2048 & 2048 & 1024 \\
Mask positions per variable & 8 & 12 & 12 & 16 \\
Locate step & \texttt{goto} & \texttt{explore} & \texttt{explore} & -- \\
\bottomrule
\end{tabular}}
\caption{Environment-specific settings. For embodied tasks the step cap applies per run, with a shared 60-step task cap for \method{} on ALFWorld.}
\label{tab:envhparams}
\end{table}

\FloatBarrier
\subsection{Calibration of \keepfix{}}
\label{app:calib}

$\tau$ and $m$ are chosen by grid search on dev failures to maximise repair success (Table~\ref{tab:calib}). For the off-policy repairer the dev set holds 138 failures of the guessing planner; for the on-policy repairer it holds the 16 dev failures of the \method{} agent. Merging nearby \textsc{fix} runs into one span helps in both cases. At the selected merge gaps ($m{=}16$ off-policy and $m{=}2$ on-policy), repair success varies by 4.3 and 6.2 percentage points, respectively, over the tested thresholds in $\tau\in[0.3,0.9]$. For the on-policy repairer at $m{=}16$, the range is 12.5 points.

\begin{table}[!htbp]
\centering
\small
\setlength{\tabcolsep}{3.5pt}
\resizebox{\columnwidth}{!}{%
\begin{tabular}{@{}lcccccc@{}}
\toprule
& \multicolumn{3}{c}{Off-policy ($n{=}138$)} & \multicolumn{3}{c}{On-policy ($n{=}16$)} \\
\cmidrule(lr){2-4}\cmidrule(lr){5-7}
$\tau$ & $m{=}0$ & $m{=}2$ & $m{=}16$ & $m{=}0$ & $m{=}2$ & $m{=}16$ \\
\midrule
0.1 & 60.9 & 63.8 & 64.5 & 62.5 & 75.0 & 62.5 \\
0.3 & 68.8 & 70.3 & 72.5 & 68.8 & \textbf{81.2} & 75.0 \\
0.5 & 71.0 & 72.5 & 75.4 & 75.0 & \textbf{81.2} & 75.0 \\
0.7 & 70.3 & 72.5 & \textbf{76.8} & 75.0 & \textbf{81.2} & 68.8 \\
0.9 & 68.8 & 72.5 & \textbf{76.8} & 75.0 & 75.0 & 62.5 \\
\midrule
token P / R at chosen & \multicolumn{3}{c}{89.5 / 93.0} & \multicolumn{3}{c}{95.0 / 99.5} \\
\bottomrule
\end{tabular}}
\caption{Dev repair success (\%) of one \keepfix{} round over threshold $\tau$ and merge gap $m$. Chosen: $\tau{=}0.7, m{=}16$ (off-policy) and $\tau{=}0.5, m{=}2$ (on-policy). Token precision and recall of the \textsc{fix} tags are measured against the alignment labels.}
\label{tab:calib}
\end{table}

\subsection{Design Choices}
\label{app:design}

Three choices that are not visible in the final system turned out to be necessary for it to work.

\paragraph{Expected observations as predicates.} Our first plan format copied the raw observation into \texttt{EXPECTED\_OBS}, including the full list of objects in a receptacle. The planner then had to predict contents it cannot see, and 48\% of its generated plans fell into an enumeration loop (\textit{a creditcard 1, 2, 3, \dots}) and never reached \texttt{[PLAN\_END]}. Replacing raw observations by predicates determined by the step removed these loops. This is the same principle as sketching, applied to the expected observations.

\paragraph{One adapter per objective.} When all objectives were trained in a single run, they reached their best dev loss at very different steps: diagnosis at about 3{,}050 optimizer steps, subgoal-level diagnosis at 3{,}355, span repair at 7{,}930 and generation at 8{,}540. Taking one checkpoint for all roles would either under-train generation or over-train diagnosis, so each role uses its own best adapter.

\paragraph{Attention masks.} DreamReasoner-8B silently runs with causal attention when no mask is passed. With causal attention, later plan tokens have no influence on infilled positions, which defeats both binding and repair. All reported results use explicit masks (Appendix~\ref{app:impl}).

\FloatBarrier

\section{Significance and Robustness}
\label{app:more}

\subsection{Statistical Significance}
\label{app:significance}

The embodied test sets contain 134, 90 and 112 tasks. On ALFWorld, three executor seeds give identical success rates in the configuration tested in Appendix~\ref{sec:robust}. Table~\ref{tab:significance} tests the main comparisons on the paired per-task outcomes: the difference in success with a 95\% confidence interval from 10{,}000 bootstrap resamples of the tasks, the discordant tasks solved by only one of the two systems, and the exact McNemar test on them. At nominal significance levels, the full method is significantly better than \pp{} after repair in all three environments ($p<10^{-8}$, $p{=}0.035$ and $p<10^{-4}$), and in ALFWorld and BabyAI also than \pp{} with our repairer. 

\begin{table}[!htbp]
\centering
\small
\setlength{\tabcolsep}{3pt}
\resizebox{\columnwidth}{!}{%
\begin{tabular}{@{}lrcrr@{}}
\toprule
\method{} (+ \keepfix{}) & $\Delta$SR & 95\% CI & Disc. & $p$ \\
\midrule
\multicolumn{5}{@{}l}{\textit{ALFWorld}}\\
full vs.\ \pp{} (final) & +23.9 & [+16.4, +31.3] & 33/1 & $<\!10^{-8}$ \\
full vs.\ \pp{} + \keepfix{} (final) & +23.9 & [+16.4, +31.3] & 33/1 & $<\!10^{-8}$ \\
no repair vs.\ \pp{} (round 0) & +47.0 & [+36.6, +57.5] & 72/9 & $<\!10^{-12}$ \\
no repair vs.\ \pp{} (final) & +8.2 & [-2.2, +17.9] & 29/18 & 0.14 \\
on- vs.\ off-policy repairer & +12.7 & [+6.7, +18.7] & 18/1 & $<\!10^{-4}$ \\
\midrule
\multicolumn{5}{@{}l}{\textit{ScienceWorld}}\\
full vs.\ \pp{} (final) & +12.2 & [+2.2, +22.2] & 17/6 & 0.035 \\
full vs.\ \pp{} + \keepfix{} (final) & +8.9 & [-1.1, +18.9] & 15/7 & 0.13 \\
no repair vs.\ \pp{} (round 0) & +6.7 & [-3.3, +16.7] & 14/8 & 0.29 \\
no repair vs.\ \pp{} (final) & +4.4 & [-5.6, +14.4] & 12/8 & 0.50 \\
\midrule
\multicolumn{5}{@{}l}{\textit{BabyAI}}\\
full vs.\ \pp{} (final) & +17.0 & [+9.8, +25.0] & 20/1 & $<\!10^{-4}$ \\
full vs.\ \pp{} + \keepfix{} (final) & +15.2 & [+7.1, +23.2] & 21/4 & $<\!10^{-3}$ \\
no repair vs.\ \pp{} (round 0) & +17.9 & [+10.7, +25.0] & 21/1 & $<\!10^{-4}$ \\
no repair vs.\ \pp{} (final) & +13.4 & [+7.1, +20.5] & 16/1 & $<\!10^{-3}$ \\
\bottomrule
\end{tabular}}
\caption{Paired comparisons (seed 1). $\Delta$SR: difference in success (points); CI: paired bootstrap over tasks; Disc.: tasks solved only by the first / only by the second system; $p$: exact two-sided McNemar test. ``Full'' is \method{} with on-policy \keepfix{}; ``no repair'' is \method{} without repair.}
\label{tab:significance}
\end{table}

\FloatBarrier
\subsection{Robustness to ScienceWorld Scoring}
\label{app:native_scoring}

\begin{figure}[!htbp]
\centering
\includegraphics[width=\columnwidth]{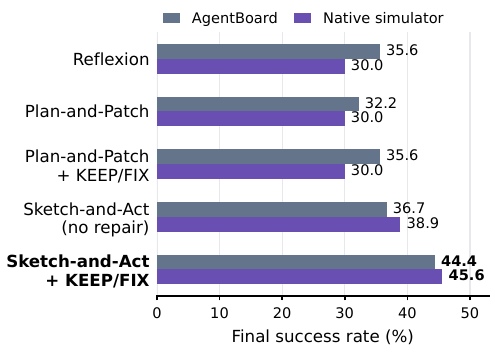}
\caption{Final ScienceWorld success on the same replayed trajectories under AgentBoard and native simulator scoring. \method{} with repair uses on-policy \keepfix{}.}
\label{fig:native_scoring}
\end{figure}

AgentBoard scores ScienceWorld tasks by completion of annotated subgoals. To check whether our results depend on that criterion, we replayed each system's final trajectory on all 90 test tasks. The replays reproduce every recorded AgentBoard outcome. We also score the same trajectories using the native simulator's success criterion, which requires a score of 100 (Figure~\ref{fig:native_scoring}).

The full \method{} achieves the highest success under both criteria. Its lead over \pp{} widens from 12.2 percentage points under AgentBoard to 15.6 under native scoring. Under native scoring, 19 tasks are solved only by \method{} with repair and 5 only by \pp{}. On the 27 lifespan tasks, \pp{} solves 2 under either criterion, and the full method solves 16 under native scoring and 15 under AgentBoard. Depending on the system and the direction of change, the criteria disagree on two to seven tasks, with most disagreements on measurement tasks.

\subsection{Robustness on ALFWorld}
\label{sec:robust}

Table~\ref{tab:robust} varies the parts that \method{} leaves unchanged: the seed, the executor, the planner backbone and the amount of training data.

\begin{table}[!htbp]
\centering
\small
\setlength{\tabcolsep}{3pt}
\resizebox{\columnwidth}{!}{%
\begin{tabular}{@{}lcccc@{}}
\toprule
& \multicolumn{2}{c}{\pp{} + Qwen3} & \multicolumn{2}{c}{\method{}} \\
\cmidrule(lr){2-3}\cmidrule(lr){4-5}
Setting & SR$_0$ & SR$_3$ & SR$_0$ & SR$_3$ \\
\midrule
Default (DreamReasoner-8B, Qwen3-8B executor) & 36.6 & 75.4 & 83.6 & 99.3 \\
\midrule
3 executor seeds, mean $\pm$ std        & 36.6\,$\pm$\,0.0 & 75.4\,$\pm$\,0.0 & 83.6\,$\pm$\,0.0 & 99.3\,$\pm$\,0.0 \\
Executor: Qwen3-4B                     & 22.4 & 44.8 & 64.2 & 73.9 \\
Executor: Mistral-7B-Instruct-v0.3     & 36.6 & 66.4 & 83.6 & 98.5 \\
Planner: Dream-v0-Instruct-7B          & 35.1 & 47.0 & 82.8 & 97.0 \\
Planner: Qwen3-8B (AR, repair by regeneration)    & 37.3 & 66.4 & 81.3 & 97.8 \\
25\% of training references            & 20.1 & 30.6 & 83.6 & 94.0 \\
50\% of training references            & 36.6 & 61.9 & 84.3 & 94.8 \\
\midrule
Oracle: object locations given in $o_0$ & 90.3 & 94.0 & -- & -- \\
\bottomrule
\end{tabular}}
\caption{Robustness on ALFWorld across seeds, executors, planner backbones, and training-data sizes. The oracle row trains and evaluates the guessing planner with privileged object locations. Changing the executor also changes the detector of \pp{}, which uses the same model. \method{} retains the default repairer in the training-data-size rows. For Dream-v0-Instruct-7B, we retrain the repairer on the same data. The autoregressive planner is trained on the same sketch targets, generates bindings, and repairs by regenerating the whole plan.}
\label{tab:robust}
\end{table}

\paragraph{Executor and seed.} The three executor seeds give identical success rates for both systems in this ALFWorld configuration. A weaker executor lowers both systems, but \method{} stays far ahead (73.9\% against 44.8\% with Qwen3-4B), and with Mistral-7B as executor (and detector) \method{} is almost unaffected (98.5\%), whereas \pp{}, whose initial success is unchanged (36.6\%), drops from 75.4\% to 66.4\% after repair, where its detector is now Mistral-7B as well.

\paragraph{Planner backbone.} With Dream-v0-Instruct-7B as the backbone of every planner and repairer, \method{} is nearly unchanged (85.8\% before and 97.0\% after repair), while \pp{} keeps its initial success (35.1\%) but repairs far less (47.0\% against 75.4\%). The AR row trains Qwen3-8B on the same sketch targets. It binds a variable by generating its values with the whole plan in the prompt and regenerates the complete plan for repair.

\paragraph{Training set size.} With less training data, the sketching agent keeps its lead: with 50\% of the references it reaches 84.3\% before and 94.8\% after repair, against 36.6\% and 61.9\% for \pp{}, and with 25\% it still reaches 94.0\% after repair, while \pp{} falls to 30.6\%.

\paragraph{Privileged location information.} The oracle row gives the guessing planner the true object locations in $o_0$, during training and at test time. This privileged information lifts its initial success from 36.6\% to 90.3\%, above the 83.6\% of the sketching agent, which shows that most of the guessing planner's failures come from the missing location evidence. After repair, however, the oracle-informed planner reaches 94.0\%, below the 99.3\% that \method{} reaches without privileged information.

\FloatBarrier

\section{Grounding and Revision Ablations}
\label{sec:abl}

\subsection{Tasks with and without Hidden Values}
\label{app:hidden}

Table~\ref{tab:hidden} groups test tasks by the number of hidden values identified from their reference replays. For ScienceWorld and BabyAI, we retain references that reach a native simulator score of 100 within 30 steps (74 and 102 tasks, respectively). The grouping counts entity variables only. On tasks without hidden values, final success is 45.8\% versus 54.2\% in ScienceWorld and 89.3\% versus 85.7\% in BabyAI, comparing \method{} with \pp{}. The gains are concentrated on tasks with hidden values, and they persist where there are two or more: in BabyAI, \pp{} solves 1 of 35 such tasks after repair and \method{} 9, and in ALFWorld \method{} solves all 17. The larger gains occur in the groups with hidden values. 

\begin{table}[!htbp]
\centering
\small
\setlength{\tabcolsep}{3pt}
\resizebox{\columnwidth}{!}{%
\begin{tabular}{@{}llrrrrr@{}}
\toprule
& & & \multicolumn{2}{c}{Round 0} & \multicolumn{2}{c}{Final} \\
\cmidrule(lr){4-5}\cmidrule(lr){6-7}
& Hidden & $N$ & \pp{} & \method{} & \pp{} & \method{} \\
\midrule
ALFWorld & 1 & 117 & 35.9 & 81.2 & 76.9 & 99.1 \\
 & $\geq$2 & 17 & 41.2 & 100.0 & 64.7 & 100.0 \\
\midrule
ScienceWorld & 0 & 24 & 50.0 & 41.7 & 54.2 & 45.8 \\
 & 1 & 35 & 34.3 & 54.3 & 37.1 & 68.6 \\
 & $\geq$2 & 15 & 6.7 & 20.0 & 6.7 & 20.0 \\
\midrule
BabyAI & 0 & 28 & 85.7 & 85.7 & 85.7 & 89.3 \\
 & 1 & 39 & 33.3 & 66.7 & 43.6 & 69.2 \\
 & $\geq$2 & 35 & 0.0 & 20.0 & 2.9 & 25.7 \\
\bottomrule
\end{tabular}}
\caption{Success (\%) by the number of hidden values in the task's reference: \pp{} (Qwen3-8B detector) and \method{} with on-policy \keepfix{}, before repair and after the last round (seed 1). ALFWorld tasks always have at least one hidden value. ScienceWorld and BabyAI eligibility is based on native replay success within 30 steps.}
\label{tab:hidden}
\end{table}

\FloatBarrier
\subsection{How Variables Are Bound}
\label{app:bindstats}

Table~\ref{tab:bindstats} summarises variable binding. Every variable is bound. The locate role needs 2.5 proposals per variable, and only 7.6\% of its proposals have to be replaced because they name a receptacle that was already visited or does not exist. The grounding check overrides the bound value in 4.7\% of the cases, and the location is corrected to where the object was actually seen in 13\% of the cases. Binding costs 1.5\,s of infilling per task.

\begin{table}[!htbp]
\centering
\small
\resizebox{\columnwidth}{!}{%
\begin{tabular}{@{}lr@{}}
\toprule
Variables per plan (1 / 2) & 99 / 35 plans \\
Locate infills per variable & 2.5 \\
Locate proposals replaced (visited / unknown) & 7.6\% \\
Bound values replaced by the grounding check & 4.7\% \\
Locations corrected to the observed receptacle & 13.0\% \\
Variables left unbound & 0 \\
Infill time per task (locate + bind) & 1.5\,s \\
\bottomrule
\end{tabular}}
\caption{Variable binding statistics on ALFWorld (134 test games, 169 variable pairs, full \method{}).}
\label{tab:bindstats}
\end{table}

\FloatBarrier
\subsection{ALFWorld Ablations}
\label{app:ablation_alfworld}

Table~\ref{tab:ablation} varies which arguments the planner defers, how the agent finds and binds them, and how it edits a failed plan.

\begin{table}[!htbp]
\centering
\small
\setlength{\tabcolsep}{3pt}
\resizebox{\columnwidth}{!}{%
\begin{tabular}{@{}lcccc@{}}
\toprule
Variant & SR$_0$ & SR$_3$ & Steps & Time (s) \\
\midrule
\method{} (full, on-policy repair) & 83.6 & 99.3 & 9.2 & 29.9 \\
\midrule
\multicolumn{5}{@{}l}{\textit{What is deferred}}\\
\quad entity variables only (locations guessed) & 28.4 & 57.5 & 15.3 & 37.8 \\
\quad location variables only (instances guessed) & 4.5 & 11.2 & 28.1 & 39.5 \\
\multicolumn{5}{@{}l}{\textit{How variables are bound}}\\
\quad locate by fixed receptacle order          & 83.6 & 99.3 & 15.5 & 29.4 \\
\quad locate by Qwen3-8B (AR) proposal          & 83.6 & 99.3 & 16.3 & 32.2 \\
\quad bind each occurrence independently        & 83.6 & 99.3 & 9.2 & 33.7 \\
\quad no grounding check                        & 83.6 & 99.3 & 9.2 & 29.7 \\
\quad no location correction                    & 82.1 & 96.3 & 9.9 & 30.5 \\
\multicolumn{5}{@{}l}{\textit{How failures are repaired}}\\
\quad off-policy \keepfix{} (guessing-planner failures) & 83.6 & 86.6 & 9.6 & 30.1 \\
\quad Qwen3 detector region + on-policy infill  & 83.6 & 83.6 & 8.9 & 30.5 \\
\quad \keepfix{} without padding ($s{=}0$)      & 83.6 & 85.8 & 9.7 & 30.2 \\
\quad \keepfix{} with one merged span           & 83.6 & 85.1 & 8.7 & 29.7 \\
\bottomrule
\end{tabular}}
\caption{Ablations on ALFWorld (134 test games). SR$_0$: success of the initial bound plan; SR$_3$: after at most three repair rounds; Steps: environment steps per task; Time: end-to-end wall-clock seconds per task; both are summed over all rounds. Inference-time variants reuse the trained adapters. The off-policy variant swaps in a separately trained repairer.}
\label{tab:ablation}
\end{table}

\paragraph{Which arguments should the sketch defer?}
A correct guess about a mug's identity is of little use if the agent searches the wrong cupboard, and reaching the right cupboard still leaves the agent committed to a particular instance if it guessed the identity upfront. On ALFWorld, deferring only entities or only locations drops first-attempt success from 83.6\% to 28.4\% or 4.5\%, respectively. With a guessed instance, the agent can exhaust its search looking for an object that does not exist. Table~\ref{tab:ablation} reports the corresponding final success and costs.

\paragraph{What does learned grounding buy?}
Fixed-order search and Qwen3-8B search proposals both reach 99.3\% final success on ALFWorld, but use 15.5 and 16.3 environment steps per task versus 9.2 for plan-conditioned search. Wall-clock costs remain similar, and fixed-order search avoids locate infills. Independent binding leaves success unchanged but increases location corrections from 22 (one per variable pair) to 249 (counted per occurrence, as each occurrence is decoded separately) and raises time from 29.9 to 33.7 seconds per task. The grounding check overrides 8 of 169 bindings without changing task success on ALFWorld; removing location correction reduces final success to 96.3\%. Appendix~\ref{app:ablation_multi} shows that the effect of these components varies by environment.

\paragraph{Which repair operations matter?}
Re-infilling the subgoal selected by the Qwen3 detector with the same span adapter recovers none of the 22 initial ALFWorld failures, and 15 of 32 attempted repairs fail to parse. The detector selects regions longer than the adapter's training spans. Removing insertion padding or collapsing the marked positions to one span reduces final success from 99.3\% to 85.8\% and 85.1\%, respectively.

\FloatBarrier
\subsection{Binding Ablations on ScienceWorld and BabyAI}
\label{app:ablation_multi}

Table~\ref{tab:ablation_multi} repeats the binding ablations of Table~\ref{tab:ablation} on ScienceWorld and BabyAI. The 30-step cap resets at each attempt. The reported step counts are means of task totals across the initial attempt and any retries, so the fixed-order search variant averages 43.1 steps on ScienceWorld and the variant without grounding checks averages 31.8 on BabyAI.

\begin{table*}[!tp]
\centering
\small
\setlength{\tabcolsep}{5pt}
\begin{tabular}{@{}lcccccccccc@{}}
\toprule
& \multicolumn{5}{c}{ScienceWorld (90 tasks)} & \multicolumn{5}{c}{BabyAI (112 tasks)} \\
\cmidrule(lr){2-6}\cmidrule(lr){7-11}
Variant & SR$_0$ & SR$_3$ & PR & Steps & Time (s) & SR$_0$ & SR$_3$ & PR & Steps & Time (s) \\
\midrule
\method{} (full, on-policy repair)     & 37.8 & 46.7 & 65.6 & 30.2 & 118.2 & 50.9 & 54.5 & 64.3 & 14.0 & 21.3 \\
\midrule
locate by fixed navigation order       & 20.0 & 24.4 & 42.1 & 43.1 & 120.6 & 50.9 & 54.5 & 64.2 & 13.6 & 19.2 \\
locate by Qwen3-8B (AR) proposal       & 21.1 & 31.1 & 55.3 & 30.1 & 111.3 & 50.0 & 53.6 & 64.5 & 12.0 & 17.7 \\
bind each occurrence independently     & 33.3 & 34.4 & 59.7 & 30.1 & 118.0 & 50.0 & 53.6 & 63.6 & 15.8 & 25.6 \\
no grounding check                     & 23.3 & 32.2 & 51.4 & 28.7 & 111.3 & 47.3 & 52.7 & 64.6 & 31.8 & 22.0 \\
\bottomrule
\end{tabular}
\caption{Binding ablations on ScienceWorld and BabyAI. As in Table~\ref{tab:ablation}, each row changes one component of the full system at inference time and reuses its trained adapters. SR$_0$: success of the initial bound plan; SR$_3$: after at most three repair rounds; PR: progress rate; Steps: environment steps per task; Time: end-to-end wall-clock seconds per task; both are summed over all rounds. The full row is run again together with the variants; on ScienceWorld it solves two more tasks in the repair rounds than the run in Table~\ref{tab:main} (46.7\% against 44.4\%), with the same SR$_0$.}
\label{tab:ablation_multi}
\end{table*}

On ALFWorld these components affect the cost of an episode more than its outcome; on ScienceWorld they decide the outcome. Replacing the plan-conditioned locate role by a fixed navigation order or by a Qwen3-8B proposal lowers first-attempt success from 37.8\% to 20.0\% and 21.1\%, and three repair rounds do not close the gap (24.4\% and 31.1\% against 46.7\%). ScienceWorld spreads its objects over several rooms that are reached through one another, and a search that ignores the plan finds fewer of them within the 30-step limit of a run: with the fixed order 31 final runs end at the step limit instead of 20, more variables stay unbound (114 against 88), and an episode takes 43\% more steps (43.1 against 30.2). The grounding check, which changes no outcome on ALFWorld, is worth 14.5 points after repair (32.2\% without it, and 23.3\% instead of 37.8\% before repair); in the full system it rejects most of the values the bind role proposes (645 of 734), so accepting the first proposal binds many variables to the wrong object. Binding each occurrence of a variable separately costs 4.5 points before repair and 12.3 points after it (34.4\%). The separately bound occurrences rarely disagree (2 cases); the loss comes with more variables left unbound (127 against 88) and more runs that end at the step limit (31 against 20).

On BabyAI the four variants stay within two points of the full system after repair (52.7\% to 54.5\% against 54.5\%, a difference of at most two tasks), which is inside the noise of a 112-task test set, so we draw no conclusion about success from them. The two locate variants solve the same number of tasks as the full system or one fewer, with fewer steps (13.6 and 12.0 steps against 14.0). Removing the grounding check has the only visible effect: first-attempt success falls from 50.9\% to 47.3\%, and the agent takes 31.8 instead of 14.0 steps per task, at about the same wall-clock time (22.0\,s against 21.3\,s). Binding each occurrence separately is the slowest variant in time (25.6\,s), as it is among the binding variants on ALFWorld (33.7\,s). On ScienceWorld the variants differ little in time (111.3\,s to 120.6\,s against 118.2\,s).

\section{Function Calling on BFCL}

\subsection{Synthetic Training Data and Protocol}
\label{app:bfcl}

BFCL has no training split, so we synthesise training tasks on its simulated APIs in five stages. We first sample random initial states (file systems, accounts, tickets, portfolios, vehicles and trips) from our own vocabularies, both for the class combinations of the test set and for unseen ones. Qwen3-8B then writes multi-turn conversations with reference calls, given the function signatures and the facts a user would know, such as the directory tree and login credentials. Every turn is executed and kept only if it parses and uses known functions, produces no error, changes the state or returns information, and every argument value in the reference calls is supported by the user text, an earlier call result, or the function documentation. The verified scenarios are augmented into the four test categories in proportions 40/20/20/20: missing function hides a needed function and reveals it in the next turn, missing parameter rewrites the request so that a required value is missing, and long context adds distractor state. Finally, we drop every synthetic turn that shares an 8-gram or an exact call list with a test entry.

\paragraph{Planner training.}
Both planners use the same 18{,}310 synthetic turns, with complete plans as generation targets for \pp{} and sketches for \method{}. The \pp{} adapter is trained jointly on 18{,}310 generation and 12{,}838 repair examples. For \method{}, we run one LoRA fine-tuning job on a mixture of generation and binding examples. We select and export the best checkpoint separately for each example type, then load the generation and binding checkpoints for their respective roles at inference time. Binding uses earlier call results. This setup uses only generation and binding examples and has no locate role.

\paragraph{Episodes.} The initial observation of a turn contains the available function documentation and the conversation so far (requests, executed calls and their truncated results). The goal and initial observation determine $K_0$. Values present in the documentation therefore remain static arguments in the sketch targets. A value can become a plan variable when it is absent from $K_0$ and first appears in a result of a call that precedes its use in the same turn. At inference, the binding check for these variables uses the conversation and observed call results (Appendix~\ref{app:grounding_protocol}). Each plan leaf is one call (\texttt{ACTION} = function name, \texttt{ARGS} = keyword arguments), and every plan ends with a \texttt{respond} leaf (\emph{done}, \emph{ask for missing information} or \emph{function unavailable}).

\paragraph{No-rollback protocol.} At test time a turn is allowed 20 live calls across all rounds. Every live call, including calls of failed rounds, is submitted to the official checker, and a round triggers repair iff it produced an error result. Repair rounds replay the successful prefix of earlier rounds from a cache (so it is not executed twice) and execute the rest on the live state; when the missing functions of a missing-function entry are revealed, the turn is treated like any other turn.

\subsection{Which Calls Fail}
\label{app:bfcl_fail}

\begin{figure}[!htbp]
\centering
\includegraphics[width=\columnwidth]{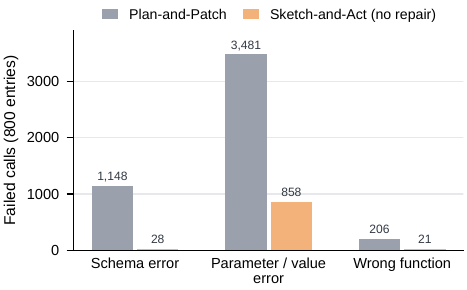}
\caption{Failed live calls on the 800 BFCL v4 multi-turn entries by category. \pp{} issues 8{,}807 live calls in total, including those of its repair rounds, and \method{} without repair 5{,}034.}
\label{fig:bfcl_fail}
\end{figure}

Figure~\ref{fig:bfcl_fail} counts the live calls of the 800 v4 entries that return an error, in three categories that follow the failure analysis of \citet{lu2026bitter}. A \emph{schema error} is a call that does not parse or violates the signature of its function (an unknown or a missing required parameter). A \emph{parameter or value error} is a well-formed call that the API rejects, for example a file that does not exist in the current directory. A \emph{wrong function} is a call to a function that does not exist. Our plans are not JSON, so the first category is judged against the function signature.

\method{} produces fewer failures of every kind: 28 schema errors against 1{,}148, 21 calls to nonexistent functions against 206, and 858 rejected values against 3{,}481. Rejected values remain its main failure; they are 17\% of its live calls, against 40\% for \pp{}. The \pp{} counts include repair rounds, which issue further calls after an error, so the totals also reflect how often each system retries.

\FloatBarrier

\section{Worked Examples}
\label{app:examples}

\begin{figure}[!htbp]
    \centering
    \includegraphics[width=\columnwidth]{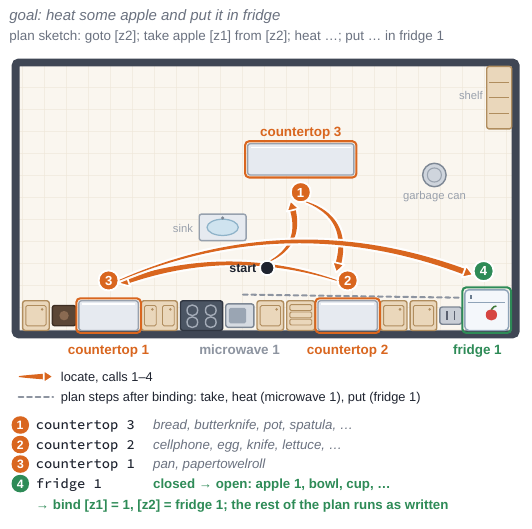}
    \caption{
    Evidence-conditioned grounding on an ALFWorld task.
    \emph{Locate} explores candidate receptacles until an
    apple is observed in the fridge. \emph{Bind} instantiates
    the corresponding entity and location variables, enabling
    execution of the remaining plan without revision.
    }
    \label{fig:search}
\end{figure}

\begin{figure*}[!tp]
\centering
\small
\textbf{(a) ALFWorld:} \textit{clean some pan and put it in countertop}\\[2pt]
\includegraphics[width=0.95\textwidth]{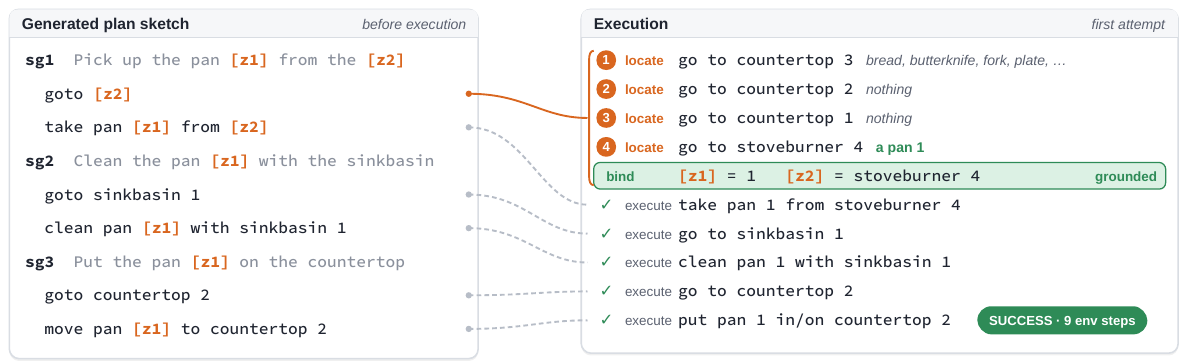}\\[6pt]
\textbf{(b) ScienceWorld:} \textit{find the animal with the longest life span, then the shortest; the animals are outside}\\[2pt]
\includegraphics[width=0.95\textwidth]{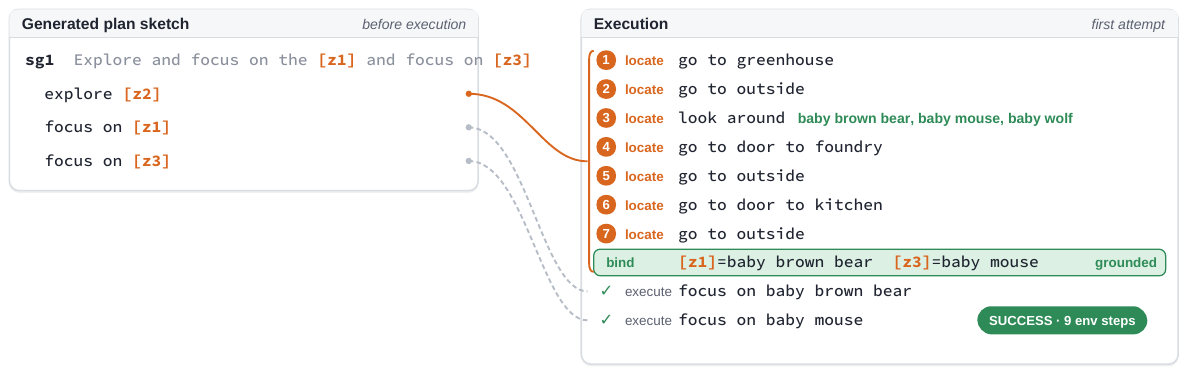}\\[6pt]
\textbf{(c) BabyAI:} \textit{pick up a yellow ball}\\[2pt]
\includegraphics[width=0.95\textwidth]{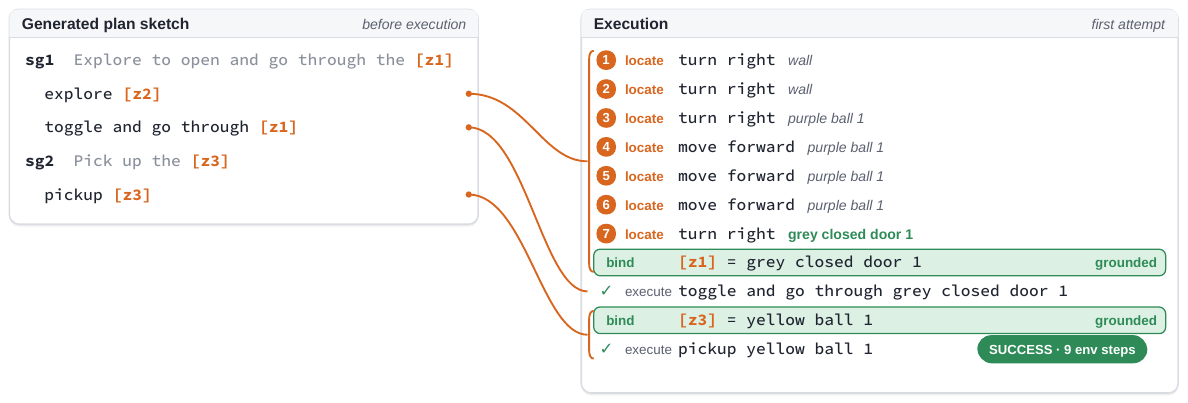}
\caption{Locate and bind on the three benchmarks. In each panel, left: the generated plan sketch; right: what was executed, with locate steps numbered, bind infills in green and the plan step each executed command comes from connected to it. (a) Four locate infills visit receptacles until a pan is observed; one bind fills every occurrence of $z_1$ and $z_2$. (b) The animals appear in the third observation, but seven bind proposals are rejected by the grounding check before both values pass, so locate keeps exploring; $z_1$ and $z_3$ are then bound together and $z_2$ is bound to the executed route. (c) The yellow ball is behind a closed door: locate turns and moves until a door comes into view, bind fills $z_1$ with it, and the ball, observed only after passing through the door, is bound to $z_3$ when the second subgoal starts. All three plans succeed on the first attempt with 9 environment steps.}
\label{fig:ex1}
\end{figure*}

\begin{figure*}[!tp]
\centering
\small
\textbf{(a) ALFWorld:} \textit{look at bowl under the desklamp}\\[2pt]
\includegraphics[width=0.95\textwidth]{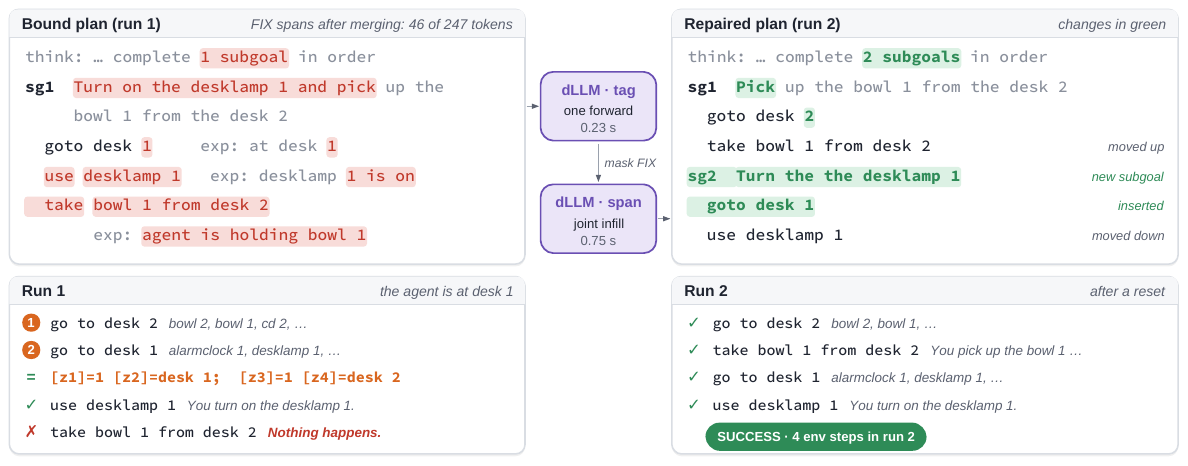}\\[8pt]
\textbf{(b) ScienceWorld:} \textit{find the animal with the shortest life span; the animals are outside}\\[2pt]
\includegraphics[width=0.95\textwidth]{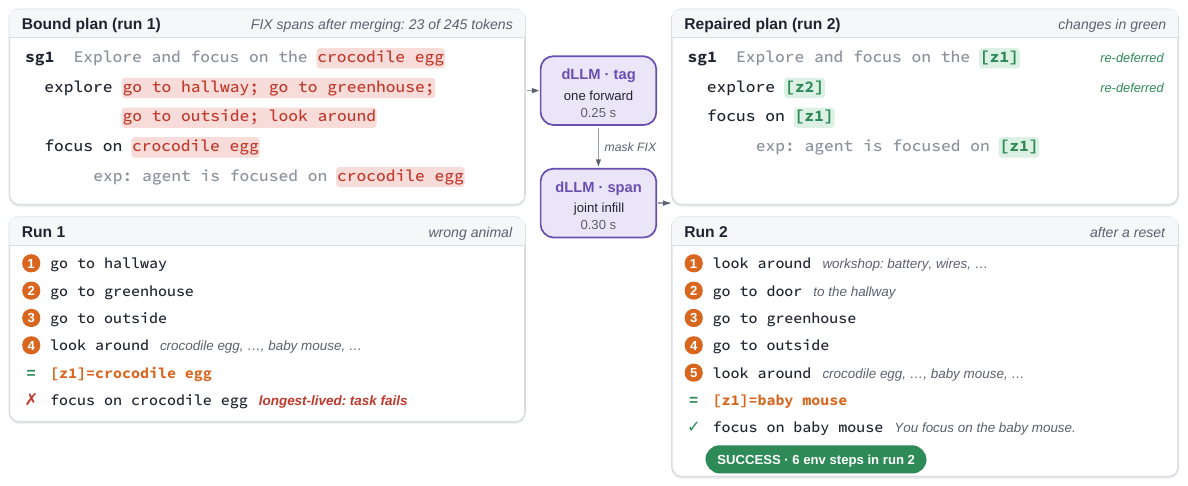}
\caption{On-policy \keepfix{} repair. In each panel, top: the bound plan of run 1 with \textsc{fix} spans after merging, one diagnosis pass and one joint span infill, and the repaired plan with changes relative to run 1 in green; bottom: the two runs. (a) A structural error: the lamp is used before the bowl is taken and the navigation back to the bowl is missing. 46 tokens are masked (38 tagged \textsc{fix}, the rest \textsc{keep} tokens inside a merge gap); the repair moves the lamp steps into a new subgoal after the \texttt{take}. The repeated ``the'' in the new intent is the model's own output. (b) A grounding error: run 1 binds the crocodile egg, the longest-lived animal. 23 of 245 tokens are tagged \textsc{fix} across four spans; the repair turns them back into variables, and run 2 re-grounds $z_1$ to the baby mouse.}
\label{fig:ex2}
\end{figure*}

\begin{figure*}[!tp]
\centering
\small
\textbf{BFCL:} \textit{turns 2 and 3 of a four-turn trading and messaging conversation}\\[2pt]
\includegraphics[width=0.95\textwidth]{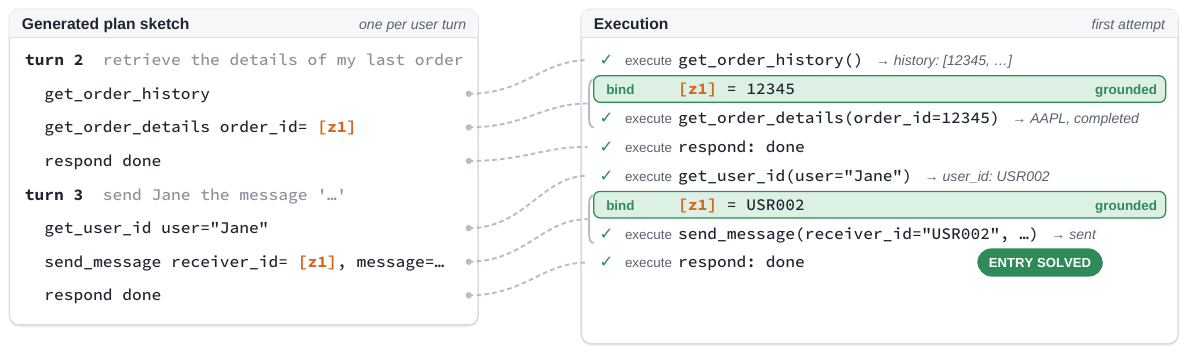}
\caption{Binding on BFCL multi-turn function calling. Left: the sketches generated for two consecutive user turns, each with one variable; right: the executed calls with their results. Each variable is bound from the result of the preceding call in the same turn and is checked against it before the dependent call is issued.}
\label{fig:ex6}
\end{figure*}

Figure~\ref{fig:search} illustrates how locate visits candidate receptacles until the target object is observed and bind then fills all occurrences of the corresponding variables. The embodied examples come from test runs of \method{} with on-policy repair. Figure~\ref{fig:ex1} shows locate and bind on each embodied benchmark, and Figure~\ref{fig:ex2} shows \keepfix{} repair. Figure~\ref{fig:ex6} shows binding from call results on BFCL, where \method{} runs without repair. Plans are abbreviated to their \texttt{ACTION}/\texttt{ARGS} fields and observations are shortened.

\paragraph{Locate and bind (Figure~\ref{fig:ex1}).}
In ALFWorld (a), the planner defers the pan and its location and writes the rest of the plan around them. Four locate infills visit three empty or irrelevant receptacles before a pan is observed, bind then fills every occurrence of $z_1$ and $z_2$ in one canvas, and the plan succeeds with 9 environment steps. The ScienceWorld task (b) asks for two animals that are ordered by a property the environment does not show. The sketch leaves both animals and the route open. The animals become visible at the third locate step, but the first bind proposals do not pass the grounding check, so the search continues through two further rooms before the bind of the longest-lived (baby brown bear) and the shortest-lived animal (baby mouse) is accepted. The BabyAI task (c) requires two dependent variables. The ball is not in the first room, so the sketch defers the door to go through ($z_1$) and the ball ($z_3$) separately. Locate scans the room until a grey door is in view; $z_1$ is bound and the door is opened and crossed, and only the observation behind the door reveals the yellow ball, which is bound when the second subgoal starts. A plan that committed to either value before execution would have to guess both.

\paragraph{\keepfix{} repair (Figure~\ref{fig:ex2}).}
In ALFWorld (a), locate visits desk 2 (bowls) and desk 1 (the lamp), and both variable pairs are bound correctly. The plan, however, uses the lamp before taking the bowl and has no navigation step back to the bowl, so the \texttt{take} fails while the agent stands at desk 1. One diagnosis pass marks 38 of 247 plan tokens as \textsc{fix} (0.23\,s), and one joint infill (0.75\,s) removes the lamp steps from the first subgoal, inserts the missing navigation and re-inserts the lamp steps as a new subgoal after the \texttt{take}. Deletions and insertions across two subgoals are thus produced by one diagnosis pass and one joint infill. In ScienceWorld (b), the error is in a bound value rather than in the plan structure: the bind accepts the crocodile egg, which passes the grounding check but has the longest life span. Diagnosis (0.245\,s) flags three name spans of three tokens each (in the intent, action arguments and expected observation) and the 14-token exploration route. Span infilling (0.304\,s) does not guess a new animal but restores the variables $z_1$ and $z_2$. Run 2 grounds them again and binds the baby mouse, succeeding after 6 environment steps. Repair can thus return a commitment to the sketch instead of replacing one guess with another.
We show no BabyAI repair example: in the recovered BabyAI tasks we inspected, the second run succeeds because locate explores differently, not because of the edited steps, or the edit itself is malformed.

\paragraph{Binding from call results on BFCL (Figure~\ref{fig:ex6}).}
In multi-turn function calling the missing values are returned by earlier calls rather than found by search, so there is no locate step. The entry in Figure~\ref{fig:ex6} has four user turns; the figure shows the two whose sketches contain a variable. In turn 2 the user asks for the details of the last order, whose identifier appears nowhere in the conversation. The sketch calls \texttt{get\_order\_history} and leaves \texttt{order\_id} open; once the history is returned, bind fills the variable with 12345 and the second call succeeds. In turn 3 the receiver of a message is known only by name, so the sketch defers \texttt{receiver\_id} until \texttt{get\_user\_id} has returned it. The entry is solved with six live calls and no error. On the same entry, \pp{} writes both arguments before any call has run (\texttt{order\_id=1199} and \texttt{receiver\_id="USR001"}, the user's own identifier): the first is rejected by the API and corrected after the error, the second sends the message to the wrong user, and the entry fails.

\section{Positioning Sketch-and-Act among Planning Paradigms}
\label{app:related}

\paragraph{Commitment under partial observability.}
\citet{huang2026commitment} study how much of a plan
an LLM agent should commit to before acting,
highlighting the trade-off between planning under
unobserved assumptions and frequent model calls.
\method{} approaches this problem from a different
perspective: rather than adjusting the planning
horizon, it separates task structure from
observation-dependent commitments within a plan.
This separation allows the plan to be constructed
globally and instantiated progressively as evidence
becomes available, without requiring the order of
generation to follow the order of execution.

\paragraph{Deferred arguments and tool use.}
ReWOO \citep{xu2023rewoo} uses evidence variables
to connect planning and tool execution, while
LLMCompiler \citep{kim2024llmcompiler} represents
function-call dependencies through references to
earlier results.
These approaches illustrate the value of deferred
argument specification.
\method{} extends this perspective to a persistent
textual plan whose unresolved arguments are
completed through evidence-driven infilling.
In embodied environments, this process includes
adaptive, plan-conditioned evidence acquisition;
in function calling, evidence is obtained from
preceding API results.
The same plan representation also supports
selective revision after execution failures.

\paragraph{Grounding in embodied planning.}
LLM-Planner \citep{song2023llmplanner} grounds
high-level subgoals through low-level search,
while LLM-Regress \citep{liu2025llmregress}
uses lifted regression with LLM-inferred
affordances to plan over unobserved objects.
These approaches address the challenges of
planning under incomplete environmental knowledge.
Our focus is on how diffusion language models
can realize evidence-driven planning directly
through a persistent textual representation,
in which argument dependencies remain explicit
and plan contents are progressively completed
and revised through conditional infilling.

\paragraph{Connections to classical planning.}
Variable-based operators \citep{fikes1971strips},
least-commitment planning \citep{penberthy1992ucpop},
deferred sensing \citep{olawsky1990deferred},
interleaved planning and execution
\citep{knoblock1995sage}, and action skeletons
\citep{garrett2020pddlstream} provide established
foundations for planning with unresolved decisions.
\method{} revisits these principles in the context
of diffusion language agents, where a textual plan
can be generated, instantiated, and revised through
a common conditional generation mechanism,
without requiring a complete symbolic model of
the environment.

\paragraph{A diffusion-native planning paradigm.}
The central distinction of \method{} lies in
organizing planning around the generative
capabilities of masked diffusion language models.
Rather than treating a plan as a sequence to be
generated and subsequently regenerated,
\method{} treats it as a persistent, partially
instantiated representation that evolves with
execution evidence.

Sketching constructs the global task structure,
grounding completes unresolved decisions, and
revision corrects erroneous decisions.
These operations are expressed through conditional
generation over selected plan positions, allowing
information acquisition to determine when plan
contents become concrete, independently of their
textual order.

Although autoregressive models can implement the
same planning principles, masked diffusion offers
a natural computational mechanism through
bidirectional conditioning, parallel generation,
and non-contiguous infilling.
Our results demonstrate the practical potential
of this alignment, achieving substantially fewer
sequential planner forward passes and lower
end-to-end latency than the autoregressive
implementation (Appendix~\ref{sec:planner_cost}).

More broadly, \method{} illustrates how agent
planning paradigms can be designed around the
generative properties of diffusion language
models, rather than directly inheriting planning
strategies developed for autoregressive models.

\FloatBarrier

\section{Prompts and Canvases}
\label{app:prompts}

In the main ALFWorld comparison, the plan-based systems share the structured plan schema, plan-generation prompt, and executor prompt from \pp{} \citep{kumar2026planandpatch}. The history-based failure detector prompt below is used by the \pp{} baseline. \method{} adds canvases for locate, bind, diagnosis, and span repair, extending the generation prompt with execution evidence and the current plan. All planner canvases are token sequences. Mask positions are written \texttt{<M>} below, and \texttt{\{\dots\}} marks a field filled at run time.

\paragraph{Plan generation (user turn; from \pp{}).} The action grammar lists \texttt{goto}, \texttt{take}, \texttt{put}, \texttt{open}, \texttt{close}, \texttt{clean}, \texttt{heat}, \texttt{cool} and \texttt{examine} with their argument patterns. The sketch planner uses the same prompt; its training targets contain variables.
\begin{promptbox}[ppsrc]{pcUser}{User turn $\cdot$ plan generation}
\begin{Verbatim}[fontsize=\scriptsize,breaklines=true,breaksymbolleft={},commandchars=\@\!\?]
Goal: @pfield!{goal}?
Initial observation: @pfield!{o_0}?
Available actions: @pfield!{action grammar}?
Return only the structured plan.
\end{Verbatim}
\end{promptbox}

\paragraph{Plan generation (system prompt; from \pp{}).} Shared by every planner role that conditions on the goal; it is wrapped in the model's chat template.
\begin{promptbox}[ppsrc]{pcSys}{System prompt $\cdot$ plan generation}
\begin{Verbatim}[fontsize=\scriptsize,breaklines=true,breaksymbolleft={},commandchars=\@\!\?]
Return one complete hierarchical plan for ALFWorld in the supplied schema.
Each leaf contains an action, arguments, and expected observation.

Rules:
1. Every object and location must include its number (e.g. 'vase 1', 'safe 1').
2. For 'take': ARGS = '<obj N> from <recep N>'.
3. For 'put': ARGS = '<obj N> in <recep N>' or '<obj N> on <recep N>'.
4. Open containers (safe, drawer, cabinet, fridge) before interacting with them.
5. If the object location is unknown, search plausible locations first.
6. Output only the plan between @ptok![PLAN_BEGIN]? and @ptok![PLAN_END]?.

Schema:
@ptok![PLAN_BEGIN]?
@ptok![GOAL]? <task goal> @ptok![/GOAL]?
@ptok![THINK]? <brief reasoning> @ptok![/THINK]?
@ptok![SG_BEGIN op=SEQ]? sgN
  @ptok![SG_INTENT]? <subgoal description> @ptok![/SG_INTENT]?
  @ptok![STEP_BEGIN]? sgN.stepM
    @ptok![ACTION]? <action> @ptok![/ACTION]? @ptok![ARGS]? <args> @ptok![/ARGS]?
    @ptok![EXPECTED_OBS]? <expected result> @ptok![/EXPECTED_OBS]?
  @ptok![STEP_END]?
@ptok![SG_END]?
@ptok![PLAN_END]?
\end{Verbatim}
\end{promptbox}

\paragraph{Locate and bind canvas.} The generation prompt, extended with the evidence, followed by the current plan in which the selected variable occurrences are replaced by 8 mask positions each. For locate, only the argument of the locate step is masked; for bind, every occurrence of the variable and of the location variable its acquisition depends on. In the implementation, plan variables are written as typed placeholder tokens.
\begin{promptbox}{pcCanvas}{Canvas $\cdot$ locate and bind}
\begin{Verbatim}[fontsize=\scriptsize,breaklines=true,breaksymbolleft={},commandchars=\@\!\?]
Goal: @pfield!{goal}?
Initial observation: @pfield!{o_0}?
Available actions: @pfield!{action grammar}?
Return only the structured plan.

Execution evidence so far:
> go to countertop 3 -> You arrive at loc 5. On the countertop 3, you see ...
> go to countertop 2 -> You arrive at loc 21. On the countertop 2, you see nothing.
@ptok!<assistant turn>?
@ptok![PLAN_BEGIN]? ...
    @ptok![ACTION]? take @ptok![/ACTION]? @ptok![ARGS]? pan @pmask!?@pmask!?@pmask!?@pmask!?@pmask!?@pmask!?@pmask!?@pmask!? from @pmask!?@pmask!?…@pmask!? @ptok![/ARGS]?
    @ptok![EXPECTED_OBS]? agent is holding pan @pmask!?@pmask!?…@pmask!? @ptok![/EXPECTED_OBS]? ...
    @ptok![ACTION]? clean @ptok![/ACTION]? @ptok![ARGS]? pan @pmask!?@pmask!?…@pmask!? with sinkbasin 1 @ptok![/ARGS]? ...
@ptok![PLAN_END]?
\end{Verbatim}
\end{promptbox}

\noindent\begin{minipage}{\columnwidth}
\paragraph{Diagnosis and span-repair canvas.} Identical up to the mode line and the plan: for diagnosis every plan token is visible and the model predicts \texttt{keep} or \texttt{fix} at each plan position; for repair the \textsc{fix} spans are replaced by padded mask runs.
\begin{promptbox}{pcDiag}{Canvas $\cdot$ diagnosis and span repair}
\begin{Verbatim}[fontsize=\scriptsize,breaklines=true,breaksymbolleft={},commandchars=\@\!\?]
The plan below failed for the same goal.
Initial observation: @pfield!{o_0}?
Selected region: ; Reason: {Diagnose the plan: mark every plan token as keep or fix
                            | Execution feedback contradicts the plan at the masked spans}
Expected: @pfield!{expected observation of the failing step}?; Observed: @pfield!{actual observation}?
Execution evidence:
> (start) -> @pfield!{o_0}?
[run 1]
> go to desk 2 -> You arrive at loc 23. On the desk 2, you see a bowl 2, a bowl 1, ...
> use desklamp 1 -> You turn on the desklamp 1.
> take bowl 1 from desk 2 -> Nothing happens.
Plan: @pfield!{plan tokens, or plan with padded @pmask!? spans}?
Return only corrected content for the editable region; preserve all other text.
\end{Verbatim}
\end{promptbox}
\end{minipage}\par

\paragraph{Executor (Qwen3-8B; from \pp{}).}
\begin{promptbox}[ppsrc]{pcExec}{Executor $\cdot$ Qwen3-8B}
\begin{Verbatim}[fontsize=\scriptsize,breaklines=true,breaksymbolleft={},commandchars=\@\!\?]
[system] You are an ALFWorld agent executing a structured plan step by step.
Given the goal, current observation, complete plan, execution history, and action
grammar, generate the single next environment action. Strictly follow the planned
actions and arguments in leaf-step order. Output only the action string on a
single line. No explanation.
[user] Goal: @pfield!{goal}?
Current observation: @pfield!{obs}?

Complete plan:
@pfield!{plan}?

Execution history:
  [@pfield!{step id}?] action=@pfield!{action}?  obs=@pfield!{observation}?  ...

Available actions:
@pfield!{environment grammar}?

Current step to execute: @pfield!{step id}? (action=@pfield!{action}?, args=@pfield!{args}?)
Next action:
\end{Verbatim}
\end{promptbox}

\paragraph{History-based failure detector (Qwen3-8B, baseline).} The prompt of \pp{}.
\begin{promptbox}[ppsrc]{pcDet}{Failure detector $\cdot$ Qwen3-8B (baseline)}
\begin{Verbatim}[fontsize=\scriptsize,breaklines=true,breaksymbolleft={},commandchars=\@\!\?]
[system] Given a goal, structured plan, and execution trace, select the smallest set
of exact step identifiers inconsistent with the observed feedback. Do not repair;
abstain if the trace identifies no defective step.
[user] Goal: @pfield!{goal}?; Current plan: @pfield!{plan}?
Execution history: [@pfield!{step id}?] action=... expected=... observed=...; ...;
Failure feedback: @pfield!{feedback}?
Return exactly: REPLAN_NEEDED: <yes or no>; STEP_IDS: <comma-separated step
identifiers; empty if no>; REASON: <brief explanation grounded only in the
execution trace>.
\end{Verbatim}
\end{promptbox}

%% file: custom.bib
@article{kumar2026planandpatch,
  title={Plan-and-Patch: Diffusion Language Models for Agentic Planning},
  author={Kumar, Syamantak and Guo, Jiang and Hamad, Hassan and Kobayashi, Hideo and Xiang, Yi and Yang, Yezhou and Qi, Yanjun and Bonadiman, Daniele and Jiang, Jiarong},
  journal={arXiv preprint arXiv:2610.10786},
  year={2026},
  url       = {https://arxiv.org/abs/2610.10786}
}

@article{ye2025dream,
  title   = {Dream 7B: Diffusion Large Language Models},
  author  = {Ye, Jiacheng and Xie, Zhihui and Zheng, Lin and Gao, Jiahui and Wu, Zirui and Jiang, Xin and Li, Zhenguo and Kong, Lingpeng},
  journal = {arXiv preprint arXiv:2508.15487},
  year    = {2025},
  url       = {https://arxiv.org/abs/2508.15487}
}

@inproceedings{nie2025llada,
  title   = {Large Language Diffusion Models},
  author  = {Nie, Shen and Zhu, Fengqi and You, Zebin and Zhang, Xiaolu and Ou, Jingyang and Hu, Jun and Zhou, Jun and Lin, Yankai and Wen, Ji-Rong and Li, Chongxuan},
  year    = {2025},
  booktitle = {Advances in Neural Information Processing Systems},
  volume    = {38},
  url       = {https://proceedings.neurips.cc/paper_files/paper/2025/hash/48b383b24230e0e6e649d9c98dae4d8c-Abstract-Conference.html}
}

@inproceedings{austin2021d3pm,
  title     = {Structured Denoising Diffusion Models in Discrete State-Spaces},
  author    = {Austin, Jacob and Johnson, Daniel D. and Ho, Jonathan and Tarlow, Daniel and van den Berg, Rianne},
  booktitle = {Advances in Neural Information Processing Systems},
  year      = {2021},
  volume    = {34},
  pages     = {17981--17993},
  url       = {https://proceedings.neurips.cc/paper_files/paper/2021/hash/958c530554f78bcd8e97125b70e6973d-Abstract.html}
}

@inproceedings{sahoo2024mdlm,
  title     = {Simple and Effective Masked Diffusion Language Models},
  author    = {Sahoo, Subham Sekhar and Arriola, Marianne and Schiff, Yair and Gokaslan, Aaron and Marroquin, Edgar and Chiu, Justin T. and Rush, Alexander and Kuleshov, Volodymyr},
  booktitle = {Advances in Neural Information Processing Systems},
  year      = {2024},
  volume    = {37},
  pages     = {130136--130184},
  doi       = {10.52202/079017-4135},
  url       = {https://proceedings.neurips.cc/paper_files/paper/2024/hash/eb0b13cc515724ab8015bc978fdde0ad-Abstract-Conference.html}
}

@inproceedings{shridhar2021alfworld,
  title     = {{ALFWorld}: Aligning Text and Embodied Environments for Interactive Learning},
  author    = {Shridhar, Mohit and Yuan, Xingdi and C{\^o}t{\'e}, Marc-Alexandre and Bisk, Yonatan and Trischler, Adam and Hausknecht, Matthew},
  booktitle = {International Conference on Learning Representations},
  year      = {2021},
  url       = {https://arxiv.org/abs/2010.03768}
}

@inproceedings{ma2024agentboard,
  title     = {{AgentBoard}: An Analytical Evaluation Board of Multi-turn {LLM} Agents},
  author    = {Ma, Chang and Zhang, Junlei and Zhu, Zhihao and Yang, Cheng and Yang, Yujiu and Jin, Yaohui and Lan, Zhenzhong and Kong, Lingpeng and He, Junxian},
  booktitle = {Advances in Neural Information Processing Systems, Datasets and Benchmarks Track},
  year      = {2024},
  volume    = {37},
  doi       = {10.52202/079017-2365},
  url       = {https://proceedings.neurips.cc/paper_files/paper/2024/hash/877b40688e330a0e2a3fc24084208dfa-Abstract-Datasets_and_Benchmarks_Track.html}
}

@inproceedings{wang2022scienceworld,
  title     = {{ScienceWorld}: Is your Agent Smarter than a 5th Grader?},
  author    = {Wang, Ruoyao and Jansen, Peter and C{\^o}t{\'e}, Marc-Alexandre and Ammanabrolu, Prithviraj},
  booktitle = {Proceedings of the 2022 Conference on Empirical Methods in Natural Language Processing},
  year      = {2022},
  pages     = {11279--11298},
  doi       = {10.18653/v1/2022.emnlp-main.775},
  url       = {https://aclanthology.org/2022.emnlp-main.775/}
}

@inproceedings{chevalier2019babyai,
  title     = {{BabyAI}: A Platform to Study the Sample Efficiency of Grounded Language Learning},
  author    = {Chevalier-Boisvert, Maxime and Bahdanau, Dzmitry and Lahlou, Salem and Willems, Lucas and Saharia, Chitwan and Nguyen, Thien Huu and Bengio, Yoshua},
  booktitle = {International Conference on Learning Representations},
  year      = {2019},
  url       = {https://arxiv.org/abs/1810.08272}
}

@inproceedings{prasad2024adapt,
  title     = {{ADaPT}: As-Needed Decomposition and Planning with Language Models},
  author    = {Prasad, Archiki and Koller, Alexander and Hartmann, Mareike and Clark, Peter and Sabharwal, Ashish and Bansal, Mohit and Khot, Tushar},
  booktitle = {Findings of the Association for Computational Linguistics: NAACL 2024},
  year      = {2024},
  pages     = {4226--4252},
  doi       = {10.18653/v1/2024.findings-naacl.264},
  url       = {https://aclanthology.org/2024.findings-naacl.264/}
}

@inproceedings{patil2025bfcl,
  title     = {The {Berkeley} Function Calling Leaderboard ({BFCL}): From Tool Use to Agentic Evaluation of Large Language Models},
  author    = {Patil, Shishir G. and Mao, Huanzhi and Yan, Fanjia and Ji, Charlie Cheng-Jie and Suresh, Vishnu and Stoica, Ion and Gonzalez, Joseph E.},
  booktitle = {Proceedings of the 42nd International Conference on Machine Learning},
  year      = {2025},
  pages     = {48371--48392},
  url       = {https://proceedings.mlr.press/v267/patil25a.html}
}

@article{yang2025qwen3,
  title   = {Qwen3 Technical Report},
  author    = {Yang, An and Li, Anfeng and Yang, Baosong and Zhang, Beichen and Hui, Binyuan and Zheng, Bo and Yu,
    Bowen and Gao, Chang and Huang, Chengen and Lv, Chenxu and Zheng, Chujie and Liu, Dayiheng and Zhou,
    Fan and Huang, Fei and Hu, Feng and Ge, Hao and Wei, Haoran and Lin, Huan and Tang, Jialong and
    Yang, Jian and Tu, Jianhong and Zhang, Jianwei and Yang, Jianxin and Yang, Jiaxi and Zhou, Jing and
    Zhou, Jingren and Lin, Junyang and Dang, Kai and Bao, Keqin and Yang, Kexin and Yu, Le and Deng,
    Lianghao and Li, Mei and Xue, Mingfeng and Li, Mingze and Zhang, Pei and Wang, Peng and Zhu, Qin and
    Men, Rui and Gao, Ruize and Liu, Shixuan and Luo, Shuang and Li, Tianhao and Tang, Tianyi and Yin,
    Wenbiao and Ren, Xingzhang and Wang, Xinyu and Zhang, Xinyu and Ren, Xuancheng and Fan, Yang and Su,
    Yang and Zhang, Yichang and Zhang, Yinger and Wan, Yu and Liu, Yuqiong and Wang, Zekun and Cui, Zeyu
    and Zhang, Zhenru and Zhou, Zhipeng and Qiu, Zihan},
  journal = {arXiv preprint arXiv:2505.09388},
  year    = {2025},
  url       = {https://arxiv.org/abs/2505.09388}
}

@inproceedings{yao2023react,
  title     = {{ReAct}: Synergizing Reasoning and Acting in Language Models},
  author    = {Yao, Shunyu and Zhao, Jeffrey and Yu, Dian and Du, Nan and Shafran, Izhak and Narasimhan, Karthik and Cao, Yuan},
  booktitle = {International Conference on Learning Representations},
  year      = {2023},
  url       = {https://openreview.net/forum?id=WE_vluYUL-X}
}

@inproceedings{shinn2023reflexion,
  title     = {Reflexion: Language Agents with Verbal Reinforcement Learning},
  author    = {Shinn, Noah and Cassano, Federico and Gopinath, Ashwin and Narasimhan, Karthik and Yao, Shunyu},
  booktitle = {Advances in Neural Information Processing Systems},
  year      = {2023},
  volume    = {36},
  doi       = {10.52202/075280-0377},
  url       = {https://proceedings.neurips.cc/paper_files/paper/2023/hash/1b44b878bb782e6954cd888628510e90-Abstract-Conference.html}
}

@inproceedings{sun2023adaplanner,
  title     = {{AdaPlanner}: Adaptive Planning from Feedback with Language Models},
  author    = {Sun, Haotian and Zhuang, Yuchen and Kong, Lingkai and Dai, Bo and Zhang, Chao},
  booktitle = {Advances in Neural Information Processing Systems},
  year      = {2023},
  volume    = {36},
  url       = {https://proceedings.neurips.cc/paper_files/paper/2023/hash/b5c8c1c117618267944b2617add0a766-Abstract-Conference.html}
}

@inproceedings{erdogan2025planandact,
  title     = {Plan-and-Act: Improving Planning of Agents for Long-Horizon Tasks},
  author    = {Erdogan, Lutfi Eren and Lee, Nicholas and Kim, Sehoon and Moon, Suhong and Furuta, Hiroki and Anumanchipalli, Gopala and Keutzer, Kurt and Gholami, Amir},
  booktitle = {Proceedings of the 42nd International Conference on Machine Learning},
  year      = {2025},
  pages     = {15419--15462},
  url       = {https://proceedings.mlr.press/v267/erdogan25a.html}
}

@inproceedings{wang2023planandsolve,
  title     = {Plan-and-Solve Prompting: Improving Zero-Shot Chain-of-Thought Reasoning by Large Language Models},
  author={Wang, Lei and Xu, Wanyu and Lan, Yihuai and Hu, Zhiqiang and Lan, Yunshi and Lee, Roy Ka-Wei and Lim, Ee-Peng},
  booktitle = {Proceedings of the 61st Annual Meeting of the Association for Computational Linguistics (Volume 1: Long Papers)},
  pages     = {2609--2634},
  year={2023},
  doi       = {10.18653/v1/2023.acl-long.147},
  url       = {https://aclanthology.org/2023.acl-long.147/}
}

@inproceedings{singh2023progprompt,
  title     = {{ProgPrompt}: Generating Situated Robot Task Plans using Large Language Models},
  author    = {Singh, Ishika and Blukis, Valts and Mousavian, Arsalan and Goyal, Ankit and Xu, Danfei and Tremblay, Jonathan and Fox, Dieter and Thomason, Jesse and Garg, Animesh},
  booktitle = {IEEE International Conference on Robotics and Automation},
  year      = {2023},
  doi       = {10.1109/ICRA48891.2023.10161317},
  url       = {https://ieeexplore.ieee.org/document/10161317/}
}

@inproceedings{liang2023code,
  title     = {Code as Policies: Language Model Programs for Embodied Control},
  author    = {Liang, Jacky and Huang, Wenlong and Xia, Fei and Xu, Peng and Hausman, Karol and Ichter, Brian and Florence, Pete and Zeng, Andy},
  booktitle = {IEEE International Conference on Robotics and Automation},
  year      = {2023},
  doi       = {10.1109/ICRA48891.2023.10160591},
  url       = {https://ieeexplore.ieee.org/document/10160591/}
}

@inproceedings{hu2022lora,
  title     = {{LoRA}: Low-Rank Adaptation of Large Language Models},
  author    = {Hu, Edward J. and Shen, Yelong and Wallis, Phillip and Allen-Zhu, Zeyuan and Li, Yuanzhi and Wang, Shean and Wang, Lu and Chen, Weizhu},
  booktitle = {International Conference on Learning Representations},
  year      = {2022},
  url       = {https://openreview.net/forum?id=nZeVKeeFYf9}
}

@inproceedings{malmi2019lasertagger,
  title     = {Encode, Tag, Realize: High-Precision Text Editing},
  author    = {Malmi, Eric and Krause, Sebastian and Rothe, Sascha and Mirylenka, Daniil and Severyn, Aliaksei},
  booktitle = {Proceedings of the 2019 Conference on Empirical Methods in Natural Language Processing and the 9th International Joint Conference on Natural Language Processing ({EMNLP}-{IJCNLP})},
  year      = {2019},
  pages     = {5054--5065},
  doi       = {10.18653/v1/D19-1510},
  url       = {https://aclanthology.org/D19-1510/}
}

@inproceedings{gu2019levenshtein,
  title     = {Levenshtein Transformer},
  author    = {Gu, Jiatao and Wang, Changhan and Zhao, Junbo},
  booktitle = {Advances in Neural Information Processing Systems},
  year      = {2019},
  volume    = {32},
  url       = {https://proceedings.neurips.cc/paper_files/paper/2019/hash/675f9820626f5bc0afb47b57890b466e-Abstract.html}
}

@article{fikes1971strips,
  title   = {{STRIPS}: A New Approach to the Application of Theorem Proving to Problem Solving},
  author  = {Fikes, Richard E. and Nilsson, Nils J.},
  journal = {Artificial Intelligence},
  volume  = {2},
  number  = {3--4},
  pages   = {189--208},
  year    = {1971},
  doi       = {10.1016/0004-3702(71)90010-5},
  url       = {https://www.sciencedirect.com/science/article/pii/0004370271900105}
}

@inproceedings{penberthy1992ucpop,
  title     = {{UCPOP}: A Sound, Complete, Partial Order Planner for {ADL}},
  author    = {Penberthy, J. Scott and Weld, Daniel S.},
  booktitle = {Proceedings of the Third International Conference on Principles of Knowledge Representation and Reasoning (KR)},
  pages     = {103--114},
  year      = {1992},
  url       = {https://dblp.org/rec/conf/kr/PenberthyW92.html}
}

@inproceedings{lu2026bitter,
  title = {The Bitter Lesson of Diffusion Language Models for Agentic Workflows: A Comprehensive Reality Check},
  author = {Lu, Qingyu and Ding, Liang and Zhang, Kanjian and Zhang, Jinxia and Tao, Dacheng},
  booktitle = {Proceedings of the 64th Annual Meeting of the Association for Computational Linguistics (Volume 1: Long Papers)},
  year = {2026},
  pages = {43997--44020},
  doi = {10.18653/v1/2026.acl-long.2036},
  url = {https://aclanthology.org/2026.acl-long.2036/}
}

@article{zhou2026diffuplan,
  title = {{DiffuPlan}: Editable Planning State for Diffusion Language Model Agents},
  author = {Zhou, Qisheng and Xiong, Zhen and Tan, Qiaoyu},
  journal = {arXiv preprint arXiv:2610.24717},
  year = {2026},
  url = {https://arxiv.org/abs/2610.24717}
}

@inproceedings{dreamreasoner,
  title     = {{DreamReasoner-8B}: Block-Size Curriculum Learning for Diffusion Reasoning Models},
  author    = {Wu, Zirui and Zheng, Lin and Ye, Jiacheng and Gong, Shansan and Zhao, Xueliang and Feng, Yansong and Bi, Wei and Kong, Lingpeng},
  booktitle = {Proceedings of the 2026 Conference on Empirical Methods in Natural Language Processing},
  year      = {2026},
  pages     = {34440--34453},
  doi       = {10.18653/2026.emnlp-main.1508},
  url       = {https://aclanthology.org/2026.emnlp-main.1508/}
}

@article{huang2026commitment,
  title     = {Planning Commitment of {LLM} under Partial Observability},
  author    = {Huang, Cassie and Cao, Zhanwei and Lee, Yeawon and Gomez, Nathalia and Yang, Zhuoyi and Harris, Ian G. and Do, Tiffany D. and Mao, Jiayuan and Zhang, Li},
  journal   = {arXiv preprint arXiv:2610.21108},
  year      = {2026},
  url       = {https://arxiv.org/abs/2610.21108}
}

@article{xu2023rewoo,
  title     = {{ReWOO}: Decoupling Reasoning from Observations for Efficient Augmented Language Models},
  author    = {Xu, Binfeng and Peng, Zhiyuan and Lei, Bowen and Mukherjee, Subhabrata and Liu, Yuchen and Xu, Dongkuan},
  journal   = {arXiv preprint arXiv:2305.18323},
  year      = {2023},
  url       = {https://arxiv.org/abs/2305.18323}
}

@inproceedings{kim2024llmcompiler,
  title     = {An {LLM} Compiler for Parallel Function Calling},
  author    = {Kim, Sehoon and Moon, Suhong and Tabrizi, Ryan and Lee, Nicholas and Mahoney, Michael W. and Keutzer, Kurt and Gholami, Amir},
  booktitle = {Proceedings of the 41st International Conference on Machine Learning},
  year      = {2024},
  pages     = {24370--24391},
  url       = {https://proceedings.mlr.press/v235/kim24y.html}
}

@inproceedings{song2023llmplanner,
  title     = {{LLM-Planner}: Few-Shot Grounded Planning for Embodied Agents with Large Language Models},
  author    = {Song, Chan Hee and Wu, Jiaman and Washington, Clayton and Sadler, Brian M. and Chao, Wei-Lun and Su, Yu},
  booktitle = {Proceedings of the IEEE/CVF International Conference on Computer Vision},
  pages     = {2998--3009},
  year      = {2023},
  doi       = {10.1109/ICCV51070.2023.00280},
  url       = {https://openaccess.thecvf.com/content/ICCV2023/html/Song_LLM-Planner_Few-Shot_Grounded_Planning_for_Embodied_Agents_with_Large_Language_ICCV_2023_paper.html}
}

@inproceedings{liu2025llmregress,
  title     = {Open-World Planning via Lifted Regression with {LLM}-Inferred Affordances for Embodied Agents},
  author    = {Liu, Xiaotian and Pesaranghader, Ali and Li, Hanze and Sukcharoenchaikul, Punyaphat and Kim, Jaehong and Sadhu, Tanmana and Jeon, Hyejeong and Sanner, Scott},
  booktitle = {Proceedings of the 63rd Annual Meeting of the Association for Computational Linguistics (Volume 1: Long Papers)},
  pages     = {20881--20897},
  year      = {2025},
  doi       = {10.18653/v1/2025.acl-long.1018},
  url       = {https://aclanthology.org/2025.acl-long.1018/}
}

@inproceedings{olawsky1990deferred,
  title     = {Deferred Planning and Sensor Use},
  author    = {Olawsky, Duane and Gini, Maria},
  booktitle = {Proceedings of the DARPA Workshop on Innovative Approaches to Planning, Scheduling and Control},
  pages     = {166--174},
  year      = {1990},
  url       = {https://www-users.cse.umn.edu/~gini/papers/Olawsky90darpa.pdf}
}

@inproceedings{knoblock1995sage,
  title     = {Planning, Executing, Sensing, and Replanning for Information Gathering},
  author    = {Knoblock, Craig A.},
  booktitle = {Proceedings of the Fourteenth International Joint Conference on Artificial Intelligence},
  pages     = {1686--1693},
  year      = {1995},
  url       = {https://ijcai.org/proceedings/1995/217}
}

@inproceedings{garrett2020pddlstream,
  title     = {{PDDLStream}: Integrating Symbolic Planners and Blackbox Samplers via Optimistic Adaptive Planning},
  author    = {Garrett, Caelan Reed and Lozano-P{\'e}rez, Tom{\'a}s and Kaelbling, Leslie Pack},
  booktitle = {Proceedings of the International Conference on Automated Planning and Scheduling},
  year      = {2020},
  doi       = {10.1609/icaps.v30i1.6739},
  url       = {https://hdl.handle.net/1721.1/130316}
}
